\documentclass{article} 
\usepackage{iclr2027_conference,times}

\usepackage{amsmath,amsfonts,bm}

\def\eqref#1{equation~\ref{#1}}

\def\1{\bm{1}}

\DeclareMathAlphabet{\mathsfit}{\encodingdefault}{\sfdefault}{m}{sl}
\SetMathAlphabet{\mathsfit}{bold}{\encodingdefault}{\sfdefault}{bx}{n}

\usepackage{hyperref}
\usepackage{url}
\usepackage{graphicx}
\usepackage{subcaption}
\usepackage{booktabs}
\usepackage{amsmath}
\usepackage{xspace}
\usepackage{multirow}
\usepackage{booktabs}
\usepackage{wrapfig}
\usepackage{float}          

\usepackage[table]{xcolor}  

\newcommand{\method}{RoPE-Filter\xspace}

\title{RoPE-Filter: Identifying Long-Range Dependencies for Long-Context Data Selection}

\author{\textbf{Suyu Zhang\quad Pengtao Ma\quad Jinlin Yu\textsuperscript{\S}\quad Junhao Feng\quad Yakun Hu} \\
\textbf{Wanru Zhang\quad Runlong Li\quad Yi Liu\textsuperscript{$\dagger$}\quad Weichong Yin\quad Dianhai Yu} \\
ERNIE Team, Baidu Inc. \\
\texttt{\{zhangsuyu01,yujinlin,liuyi22\}@baidu.com}}

\iclrfinalcopy
\begin{document}

\maketitle

{\renewcommand{\thefootnote}{\fnsymbol{footnote}}%
\footnotetext[2]{Corresponding author.}%
\footnotetext[4]{Project lead.}}

\begin{abstract}
Long-context modeling is a core capability of large language models.
Continued pretraining on long-context data is a standard approach for
extending model context windows. Effective long-context extension
requires data with strong long-range dependencies, but simply
increasing the length of training sequences does not reliably improve
long-context capabilities. 
In this work, we introduce the Frequency-band Selection Gain (FSG), a
distance-resolved measure that quantifies how individual RoPE frequency bands
contribute to distinguishing attended keys from other keys at the same
relative distance. Across multiple LLMs, we find that low-frequency bands
consistently exhibit dominant FSG at long distances, and that the boundary
separating the active low-frequency and high-frequency regions can be
approximately predicted from the RoPE configuration and the distance scale.
Based on this observation, we propose RoPE-Filter, which exploits this
frequency-dependent long-range behavior for long-context data selection.
Specifically, RoPE-Filter weakens the low-frequency contributions to attention
logits only in long-range interactions and uses the resulting prediction
damage relative to the original model to identify documents with stronger
long-range dependencies. Experiments across widely used long-context
benchmarks show that models trained on data selected by RoPE-Filter achieve
better performance than those trained on data selected by existing open-source
methods. Our code is available at \url{https://github.com/ernie-research/ropefilter}.
\end{abstract}

\section{Introduction}
Long-context language models are increasingly important for tasks that require 
understanding long documents and reasoning over retrieved evidence. 
A common approach to extending the context window of a pretrained language model 
is to continually pretrain it on long sequences. However, many long-context documents 
do not contain meaningful dependencies across distant positions. In contrast, documents 
that require distant information for accurate prediction provide stronger training signals 
for learning to use long contexts and can more effectively improve the long-context 
capabilities of pretrained models. 
Although positional scaling methods can enlarge the accessible context window~\citep{PI,yarn,longrope}, strong long-context capability still depends on the training data. Therefore, identifying documents with meaningful long-range dependencies is critical.

Using an LLM as the scoring model is a common practice in long-context data selection~\citep{longattn,ladm,longfilter,prolong_data}. Existing approaches typically estimate long-range dependence from observable document- or model-level signals. While such signals can be useful for data selection, they do not directly reveal which internal mechanisms enable the model to select and use distant information. This motivates us to ask a more fundamental question: which components of the model are functionally involved in long-range information selection?

RoPE provides a natural lens for studying this question because it directly couples relative token distance with the attention computation~\citep{rope}.
For a pair of tokens separated by distance $\Delta$, the phase difference in each rotary dimension grows with $\Delta$, while the growth rate is 
determined by the corresponding rotary frequency. As a result, the contribution of each frequency band changes systematically with token distance. 

Motivated by this, we define the Frequency-band Selection Gain (FSG), a distance-resolved measure of how strongly each RoPE frequency band contributes to the keys preferred by the model within a given distance range, rather than simply measuring its absolute logit magnitude. Across different models and attention heads, we find that FSG becomes increasingly concentrated in low-frequency bands at long distances. More importantly, the active low-frequency region exhibits a clear distance-dependent boundary. This boundary closely follows the RoPE block whose phase reaches approximately half a rotation at the corresponding distance, allowing the active region to be predicted directly from the RoPE configuration and the distance scale. We further validate the functional significance of this region through targeted interventions. Attenuating the predicted low-frequency region selectively degrades long-range retrieval while largely preserving short-context behavior, whereas interventions on neighboring or randomly selected high-frequency bands have substantially smaller effects. Together, these results show that the identified frequency region provides a targeted way to probe the model's use of distant information.

This observation suggests a way to assess long-range dependence at the document level. 
Intuitively, a document with stronger long-range dependencies should suffer a larger relative increase in
perplexity when its long-range information pathway is attenuated.
Based on this principle, we propose RoPE-Filter, a training-free method for long-context data selection. RoPE-Filter selectively attenuates the predicted low-frequency region in long-range attention interactions and measures the resulting relative increase in perplexity compared with the original model. We use this increase as the document score and prioritize documents with larger scores for long-context continual pretraining.

Our main contributions are summarized as follows:

\begin{itemize}
    \item We reveal a distance-dependent frequency structure in long-range information selection. Using Frequency-band Selection Gain (FSG), we find that the active RoPE region shifts toward lower frequencies as distance increases, and that its boundary closely follows the half-rotation scale determined by the RoPE configuration and distance. Targeted interventions further confirm the functional importance of this region for long-range retrieval.

    \item We propose RoPE-Filter, a training-free long-context data selection
    method. To the best of our knowledge, we are the first to leverage the
    frequency-band mechanism of RoPE for long-context data selection.
    
    \item Experiments across multiple data domains and scoring models show that models trained on data selected by RoPE-Filter achieve stronger long-context performance than those trained on data selected by existing open-source methods.
\end{itemize}

\section{Related Work}

\subsection{Pretraining Language Models for Extended Contexts}
\label{sec:related-work:long-context-training}
The long-context ability of a pretrained language model is not determined by
the training sequence length alone. Position Interpolation, YaRN, LongRoPE, and related
approaches modify or extend positional representations before or during
long-context training\citep{PI,yarn,longrope,pose}.
The continued pretraining recipe matters, including the training budget,
sequence length schedule, learning rate schedule, and attention pattern used
during context extension\citep{abf,longskywork}.
The quality and composition of the training data determine which dependencies
the model learns. Studies on domain reweighting and data mixture optimization
show that domains contribute unequally and their effects depend on the
mixture proportions\citep{doremi,regmix,DCLM}. 
The ratio of long to short data and the document sampling strategy also play a role in how well the
model uses long contexts. Document packing and attention across document boundaries determine which dependencies are available during
training \citep{llama3,dataengineering,prolong_train,quest}. 
All of these factors influence the
performance of the resulting long-context model.

\subsection{Data Selection for Language Model Pretraining}
\label{sec:related-work:data-selection}

Existing data selection methods for language model pretraining primarily target general corpus quality. They combine language identification, text extraction, removal of malformed or low-quality content, deduplication, and heuristic rules to reduce noise and repetition in web data 
\citep{ccnet,DSIR,dolma,redpajama,wanjuancc}. Another line of work uses model-based quality scores to select documents with higher educational value, informativeness, or overall pretraining utility \citep{FineWeb,DCLM,QuRating}. Recent curation pipelines further combine multiple quality classifiers and reduce the use of aggressive heuristic filters to retain more unique content while preserving data quality \citep{NemotronCC}. These approaches improve the general quality and training value of pretraining corpora, but their selection criteria do not directly measure whether distant tokens contribute to next-token prediction.

Long-context data selection focuses on identifying training samples that contain meaningful dependencies across distant positions, with the goal of making context length extension more efficient. Linguistic metrics can measure properties such as coherence, cohesion, and complexity \citep{longwanjuan}. However, these metrics may not fully align with the underlying mechanisms of LLMs. Attention-based approaches measure dependencies between tokens or spans using attention scores \citep{ladm,longattn}. Because these approaches primarily rely on the absolute magnitude of attention scores, repeated local patterns can produce consistently high scores even when they do not reflect meaningful long-range dependencies. Other approaches select data based on differences in model signals under long and short context windows, using these differences to estimate the contribution of extended context \citep{prolong_data,longfilter}.

\subsection{RoPE Frequency Mechanisms}
\label{sec:related-work:rope}
RoPE represents relative position by rotating 2D blocks of query and key
vectors at different frequencies \citep{rope}. Recent studies show that
different frequency bands in RoPE serve different functional roles in language
models~\citep{roundwego,Onthetoken,datashaperope}. However, these studies primarily 
analyze absolute attention magnitudes and do not examine the relative differences in attention preferences
among keys within a local text span or distance range. They do not systematically study RoPE in relation to 
long-range dependency modeling and long-context data selection.

\section{Methodology}
\label{sec:method}

We first study how RoPE frequency bands contribute to information selection across different query--key distances. This analysis reveals a distance-dependent low-frequency region whose boundary can be predicted from the RoPE configuration and distance scale. We then use this frequency structure to construct RoPE-Filter, which measures a document's reliance on distant information through targeted long-range intervention and the resulting change in predictive likelihood.

\subsection{Background and Notation}
Let $d$ denote the attention head dimension. RoPE partitions
each query and key vector into $d/2$ 2D blocks indexed by $r$.
The angular frequency of block $r$ is
\begin{equation}
    \theta_r=b^{-2r/d},
    \label{eq:freq}
\end{equation}
where $b$ is the RoPE base. Smaller block indices correspond to higher
frequencies, while larger block indices correspond to lower frequencies.
For a query at position $p$ and a key at position $q$, let
$\Delta=p-q\ge 0$ denote their relative distance. In RoPE block $r$, their
rotated inner product uses the relative rotation
\begin{equation}
    R(-\Delta\theta_r)
    =
    \begin{bmatrix}
        \cos(\Delta\theta_r) & \sin(\Delta\theta_r) \\
        -\sin(\Delta\theta_r) & \cos(\Delta\theta_r)
    \end{bmatrix}.
    \label{eq:relative-rotation}
\end{equation}

The inner product of the rotated query and key vectors in the 2D RoPE block $r$ is
\begin{align}
  c_r(p,q)
  &=
  q_p^{(r)\mathsf{T}}
  R(-\Delta\theta_r)
  k_q^{(r)}
  \nonumber\\
  &=
  \begin{bmatrix}
    q_{p,1}^{(r)} & q_{p,2}^{(r)}
  \end{bmatrix}
  \begin{bmatrix}
    \cos(\Delta\theta_r) & \sin(\Delta\theta_r) \\
    -\sin(\Delta\theta_r) & \cos(\Delta\theta_r)
  \end{bmatrix}
  \begin{bmatrix}
    k_{q,1}^{(r)} \\
    k_{q,2}^{(r)}
  \end{bmatrix}
  \nonumber\\
  &=
  \left(
    q_{p,1}^{(r)}k_{q,1}^{(r)}
    +q_{p,2}^{(r)}k_{q,2}^{(r)}
  \right)\cos(\Delta\theta_r)
  \nonumber\\
  &\quad+
  \left(
    q_{p,1}^{(r)}k_{q,2}^{(r)}
    -q_{p,2}^{(r)}k_{q,1}^{(r)}
  \right)\sin(\Delta\theta_r).
  \label{eq:block-contribution}
\end{align}

We write
\begin{equation}
  A_r(p,q)
  =
  q_{p,1}^{(r)}k_{q,1}^{(r)}
  +q_{p,2}^{(r)}k_{q,2}^{(r)},
  \qquad
  B_r(p,q)
  =
  q_{p,1}^{(r)}k_{q,2}^{(r)}
  -q_{p,2}^{(r)}k_{q,1}^{(r)}.
  \label{eq:content-coefficients}
\end{equation}
Then,
\begin{align}
  c_r(p,q)
  &=
  A_r(p,q)\cos(\Delta\theta_r)
  +
  B_r(p,q)\sin(\Delta\theta_r)
  \nonumber\\
  &=
  \rho_r(p,q)
  \cos\bigl(\Delta\theta_r+\phi_r(p,q)\bigr),
  \label{eq:block-amplitude-phase}
\end{align}
where
\begin{equation}
  \rho_r(p,q)
  =
  \sqrt{A_r(p,q)^2+B_r(p,q)^2}
  =
  \left\lVert q_p^{(r)}\right\rVert
  \left\lVert k_q^{(r)}\right\rVert,
  \qquad
  \tan\bigl(\phi_r(p,q)\bigr)
  =
  -\frac{B_r(p,q)}{A_r(p,q)}.
  \label{eq:block-amplitude-phase-parameters}
\end{equation}
This representation separates the magnitude and phase offset determined by
the query and key vectors from the phase change induced by their relative
distance. As the relative distance $\Delta$ increases, high-frequency blocks accumulate phase more rapidly, whereas low-frequency blocks vary more slowly and remain more stable over long distances.

\subsection{Measuring Block Contributions to Attention}
\label{sec:method:measurement}

\begin{figure}[t]
    \centering
    \includegraphics[width=\linewidth]{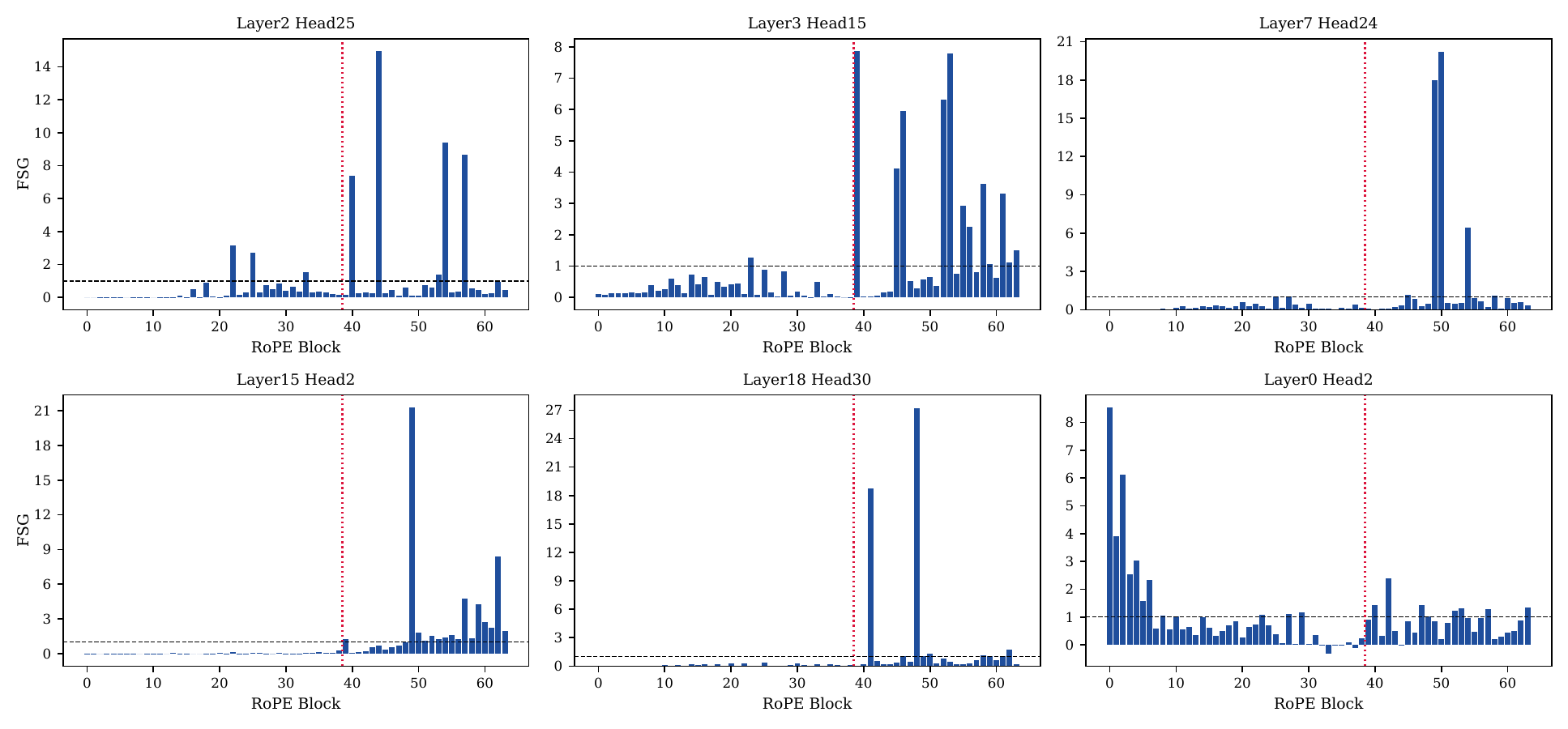}
    \caption{Per-head FSG spectra of Llama-3.1-8B at $\Delta\!\approx\!64$K.
    Bars are $\hat{s}_r$ per RoPE block. The dashed line marks equal contribution
    ($\hat{s}_r\!=\!1$) and the dotted line marks the half-rotation boundary
    $r^{*}\!=\!39$. The first five heads are representative of the ${>}90\%$ whose
    FSG mass concentrates in the low-frequency region $r\!\ge\!r^{*}$. The last
    panel is a rare exception. The same head-level pattern on Qwen3-0.6B-Base and Qwen3-8B-Base is shown in Appendix~\ref{app:head-fsg-more-models}.}
    \label{fig:head_fsg}
\end{figure}

\begin{figure}[t]
    \centering
    \includegraphics[width=\linewidth]{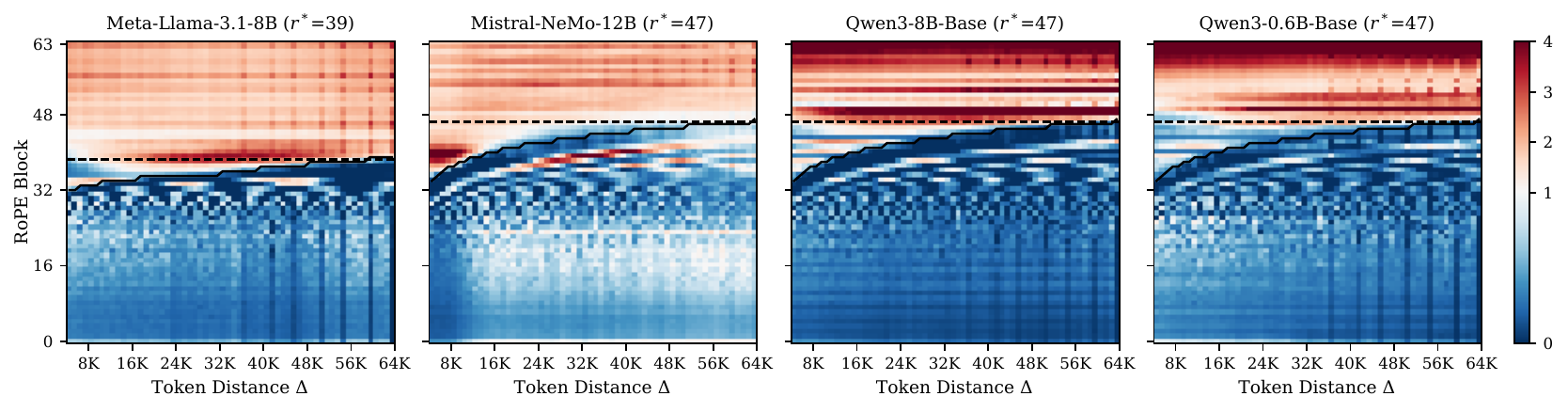}
    \caption{FSG over RoPE blocks and token distances for four models under their
    native configurations. Color shows $\hat{s}_r(\Delta)$, with $1$ denoting equal
    contribution. The solid line marks the distance-dependent boundary
    $r^{*}(\Delta)$, and the dashed line marks the boundary at $T=64$K.}
    \label{fig:heatmap_4model}
\end{figure}

Our intervention targets the RoPE blocks that support the selection of
relevant information at long distances. We are motivated by the observation that attention to a retrieved needle
forms a distinct peak relative to surrounding distractors, whereas
repetitive data produces a flatter attention distribution with smaller
variations among positions within the same distance range. This contrast
leads us to measure how RoPE blocks contribute to the model's relative
attention preferences among tokens within each distance range.

We first decompose the attention logit into contributions from individual
RoPE blocks. Using Eq.~\ref{eq:block-amplitude-phase}, the attention
logit $a_{pq}$ for a query at position $p$ and a key at position $q$ is
\begin{equation}
    a_{pq}
    =
    \frac{1}{\sqrt{d}}
    \sum_{r=0}^{d/2-1} c_r(p,q),
    \qquad
    c_r(p,q)
    =
    \rho_r(p,q)
    \cos\bigl(\Delta\theta_r+\phi_r(p,q)\bigr),
    \label{eq:blockdecomp}
\end{equation}

To measure how each RoPE block contributes to the model's attention
preference within a given distance range, we define a block-level selection gain.
Let $\pi_{pq}$ be the attention weight from query $p$ to key $q$,
$\mathcal{Q}_p(\Delta)$ the set of keys in a distance bin centered at
distance $\Delta$ from query $p$, and $\sigma_p(\Delta)$ the standard
deviation of the logits $\{a_{pq}:q\in\mathcal{Q}_p(\Delta)\}$.
For block $r$, we define

\begin{equation}
    g_r(\Delta)
    =
    \frac{1}{\sqrt{d}\,\sigma_p}
    \left[
    \frac{
        \sum_{q\in\mathcal{Q}_p(\Delta)}
        \pi_{pq}c_r(p,q)
    }{
        \sum_{q\in\mathcal{Q}_p(\Delta)}\pi_{pq}
    }
    -
    \frac{
        \sum_{q\in\mathcal{Q}_p(\Delta)}c_r(p,q)
    }{
        |\mathcal{Q}_p(\Delta)|
    }
    \right].
    \label{eq:gain}
\end{equation}
Here, $|\mathcal{Q}_p(\Delta)|$ denotes the number of keys in the distance bin.
A larger gain indicates that the block contributes more to keys the model
attends to within that bin. To compare the relative contributions of RoPE blocks to attention selection,
we define the Frequency-band Selection Gain (FSG):
\begin{equation}
    \hat{s}_r(\Delta)
    =
    \frac{d}{2}\,
    \frac{g_r(\Delta)}{\sum_{r'=0}^{d/2-1} g_{r'}(\Delta)}.
    \label{eq:share}
\end{equation}

To investigate the band patterns exhibited by models when processing long
documents, we first probe 500 documents of 64K--128K tokens using 1K-wide
distance bins and retain only bins with $\Delta>4$K. 
We first examine Llama-3.1-8B at $\Delta=64$K and find that over 90\% of
its attention heads exhibit FSG concentrated in low-frequency blocks,
as illustrated by the first five panels of Figure~\ref{fig:head_fsg}.
Very few heads lack this pattern, as illustrated by the sixth panel.
Moreover, the active low-frequency region exhibits a relatively stable boundary.

We observe the same pattern in other models. For example, in
Qwen3-8B-Base, low-frequency blocks continue to dominate FSG for bins
at $\Delta=64$K, despite its native 32K context window (Appendix~\ref{app:head-fsg-more-models}). This
pattern also persists after extending the model to 64K with YaRN without
additional training (Appendix~\ref{app:yarn-frequency-boundary}). These observations suggest that low-frequency
dominance is shared across model families and is preserved under
training-free YaRN extension.

We further probe documents of 8K--64K tokens to examine how this boundary
varies with document length. As document length and the query--key
distance $\Delta$ increase, the boundary of the active low-frequency
region shifts toward lower frequencies.

Interestingly, the observed boundary is approximately aligned with the
frequency block at which the RoPE phase reaches half a rotation over the
corresponding distance scale. Specifically, for a distance $T$, the
half-rotation boundary is given by
\begin{equation}
    \mathcal{B}^{*}(T)
    =
    \{r:\theta_r T\leq\pi\}
    =
    \{r\geq r^{*}(T)\},
    \qquad
    r^{*}(T)
    =
    \left\lceil
    \frac{d}{2}
    \frac{\ln(T/\pi)}{\ln b}
    \right\rceil ,
    \label{eq:rstar}
\end{equation}
where $\theta_r=b^{-2r/d}$ and $b$ is the RoPE frequency base. 
To assess how well this boundary matches the observed patterns, we plot
FSG across RoPE blocks and query--key distances for four models spanning
different sizes and families in Figure~\ref{fig:heatmap_4model}.
At each distance, we aggregate selection gains
across all attention heads before normalizing them as in
Eq.~\ref{eq:share}. The solid black curve marks the theoretical boundary
$r^{*}(T)$ with $T=\Delta$, computed from each model's effective RoPE
frequencies. Across all four models, this boundary approximately delineates the
active low-frequency region. This agreement suggests that RoPE configuration and distance can predict
the active low-frequency boundary without model-specific probing.

\subsection{Long-range Attention Decay and the Document Score}
\label{sec:method:RoPE-Filter}
Following Eq.~\ref{eq:rstar}, we select the low-frequency band
\begin{equation}
  \mathcal{F}
  =
  \mathcal{B}^{*}(T)
  =
  \{r^{*}(T),\ldots,d/2-1\}.
  \label{eq:band}
\end{equation}

For a document $X$ with $n$ tokens, we define $W=\min(n,W_{\max})$ as the scoring window length, where $W_{\max}$ is a preset maximum window, $\Delta=p-q$ the query-key
distance, $D$ the local window length, and $m$ the number of tokens preserved at the beginning of the document.
We define the decay factor as
\begin{equation}
  g(p,q)=
  \begin{cases}
    1, & q\le m \ \text{or}\ 0\le\Delta\le D,\\[4pt]
    1-\left(\dfrac{\Delta-D}{W-D}\right)^2,
      & q>m \ \text{and}\ D<\Delta<W.
  \end{cases}
  \label{eq:decay}
\end{equation}

The decayed attention logit is
\begin{equation}
  a^{\mathrm{decay}}_{pq}
  =
  \frac{1}{\sqrt{d}}
  \left[
    \sum_{r\notin\mathcal{F}} c_r(p,q)
    +
    g(p,q)\sum_{r\in\mathcal{F}} c_r(p,q)
  \right].
  \label{eq:weak}
\end{equation}
This decay weakens the model's use of distant information while preserving
the first $m$ keys and the local window $D$. 
We evaluate next-token probabilities at positions $\mathcal{T}_D=\{t:D<t\le W\}$. 
Its perplexity under branch $b\in\{\mathrm{original},\mathrm{decay}\}$ is

\begin{equation}
  \mathrm{PPL}_{b}(X)
  =
  \exp\left(
    -\frac{1}{|\mathcal{T}_D|}
    \sum_{t\in\mathcal{T}_D}
    \log P_{b}(x_t\mid x_{<t})
  \right).
  \label{eq:ppl}
\end{equation}
We perform one forward pass per branch and score the document by
the relative perplexity increase:
\begin{equation}
  S(X)=
  \frac{
    \mathrm{PPL}_{\mathrm{decay}}(X)
    -
    \mathrm{PPL}_{\mathrm{original}}(X)
  }{
    \mathrm{PPL}_{\mathrm{original}}(X)
  }.
  \label{eq:score}
\end{equation}
We retain the documents with the highest scores for continued pretraining.
Stronger long-range dependencies are expected to yield larger relative
perplexity increases under decay, whereas documents without such
dependencies should show little increase. The decay acts on eligible
long-range interactions between any pair of positions throughout the
scoring window, allowing the score to capture long-range dependencies
across the document. Appendix~\ref{app:case-study} shows representative high- and low-scoring documents.

\section{Experiments}
\label{sec:experiments}

\subsection{Experimental Setup}
\label{sec:experimental-setup}

\paragraph{Long-document Scoring and Selection.}
From the ArXiv, Book, and CommonCrawl domains of
SlimPajama-627B~\citep{slimpajama}, we use length thresholds of $16$K, $64$K,
and $32$K tokens, respectively, to obtain $10$B-token long-document pools
(ArXiv-Long-10B, Book-Long-10B, and CommonCrawl-Long-10B) and $0.4$B-token
short-document pools (ArXiv-Short-0.4B, Book-Short-0.4B, and
CommonCrawl-Short-0.4B).
In large-scale long-context pretraining data selection, scoring long documents
at their full lengths is prohibitively expensive. 
A common practice is to sample the first $W$ tokens to estimate the quality of the entire document.
Accordingly, we compare RoPE-Filter with LongAttn~\citep{longattn},
LADM~\citep{ladm}, and LongFilter~\citep{longfilter}, using a maximum scoring window of $W_{\max}=64$K.
We use Qwen3-8B-Base extended to $64$K with YaRN as the primary scoring model.
Each method selects the $1.6$B tokens with the highest scores from
each of ArXiv-Long-10B, Book-Long-10B, and CommonCrawl-Long-10B.
Additionally, we score documents with Llama-3.1-8B to evaluate the
generalizability of our method across different scoring models.

\paragraph{Training Configuration and Evaluation.}
\label{sec:training-config}
For each domain, we combine the selected $1.6$B long-documents with the
same $0.4$B short-documents, yielding ArXiv-2B, Book-2B, and CommonCrawl-2B with a long-to-short ratio of $8{:}2$. 
We pack each dataset into $128$K sequences using Best-Fit Decreasing
(BFD)~\citep{bfd}. We continually pretrain Llama-3-8B-Base on the packed
data on 4 nodes with 8 NVIDIA H800 GPUs per node. 
See Appendix~\ref{app:training-full} for the full training configuration and
the choice of an $8{:}2$ long-to-short ratio under a $2$B token budget.
We evaluate the continually pretrained models on common long-context
benchmarks to assess the long-range dependencies in the selected data. These
benchmarks include HELMET~\citep{helmet}, RULER~\citep{ruler},
LongBench v2~\citep{longbenchv2}, MRCR-v2~\citep{openai_mrcr}, 
AA-LCR~\citep{aa_lcr}, and LongProc~\citep{ye25longproc}, covering
complementary capabilities in long-context retrieval,
multi-hop reasoning, cross-document information synthesis, long-form
summarization, and procedural generation.
We also evaluate the models on IFEval~\citep{ifeval}, BBH~\citep{bbh},
GSM8K~\citep{gsm8k}, GPQA~\citep{gpqa}, and MMLU-Pro~\citep{mmlupro} to
assess whether their short-context capabilities are degraded.
For the main results in Table~\ref{tab:main-results}, we run CPT and SFT
once per random seed ($\{1,2,42\}$) and report the mean over the three
resulting models. For LongBench v2 and AA-LCR, each model is evaluated
twice and the two runs are averaged before averaging across seeds.
All ablation experiments use a single training run.
Evaluation details are provided in Appendix~\ref{app:benchmarks}.

\paragraph{RoPE-Filter Setting and Ablations.}
We use a local window of $D=4$K and exempt the first $m=8$ tokens from the
decay intervention. Given a scoring model, we apply the decay defined in Eq.~\ref{eq:decay} to all of its attention heads. Scoring a $10$B
candidate pool takes approximately $4$ hours using $64$ NVIDIA H800 GPUs. No
further hyperparameter tuning is required. 
To reduce computational cost, we conduct all ablation and supplementary
experiments only on the Book domain, while the main experiments cover all three domains.
\subsection{Evaluation across Mainstream Long-Context Benchmarks}
\label{sec:main_results}

\begin{figure}[t]
    \centering
    \includegraphics[width=0.72\linewidth,height=0.20\textheight,keepaspectratio]{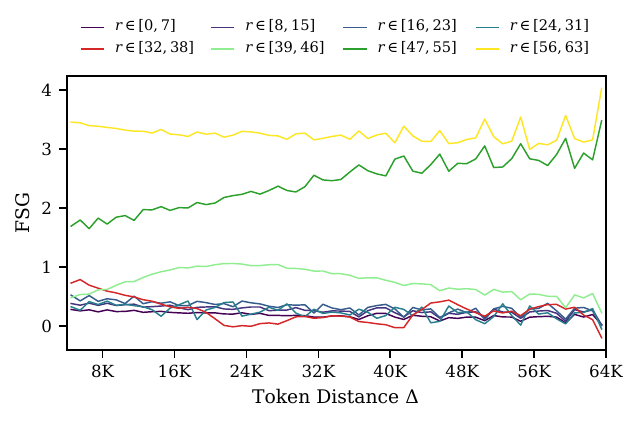}
    \caption{Mean FSG across RoPE blocks within each frequency band as a
    function of query--key distance in Qwen3-8B-Base with YaRN.}
    \label{fig:band_fsg}
\end{figure}

In Section~\ref{sec:method:measurement}, we find that low-frequency
dominance persists after YaRN extension and that
Eq.~\ref{eq:rstar} approximately predicts the active region's boundary.
For Qwen3-8B-Base extended to $64$K with YaRN, applying this criterion to
the original RoPE configuration (Appendix~\ref{app:yarn-frequency-boundary})
gives $\mathcal{F}=\{47,\ldots,63\}$.
Figure~\ref{fig:band_fsg}, which aggregates selection gains across all heads
at each block and distance, further supports this frequency boundary.

\begin{table}[t]
\centering
\caption{Performance of different data-selection methods using Qwen3-8B-Base
extended to $64$K with YaRN as the scoring model.
Within each domain, the best and second-best results in each column
are shown in \textbf{bold} and \underline{underlined}, respectively.}
\label{tab:main-results}
\small
\setlength{\tabcolsep}{4pt}
\renewcommand{\arraystretch}{1.18}
\resizebox{\linewidth}{!}{%
\begin{tabular}{@{}llccccccc@{}}
\toprule
\textbf{Domain}
& \textbf{Method}
& \textbf{HELMET}
& \textbf{LongBench v2}
& \textbf{RULER}
& \textbf{MRCR v2}
& \textbf{AA-LCR}
& \textbf{LongProc}
& \textbf{Overall} \\
\midrule

& LongAttn
& 58.69 & \textbf{26.50} & \underline{74.01} & 9.78 & \underline{7.17} & 9.41 & 30.92 \\
& LADM
& 62.71 & 25.40 & 72.94 & \underline{11.42} & 6.00 & \textbf{11.71} & \underline{31.70} \\
& LongFilter
& \underline{64.67} & 25.85 & 73.27 & 8.63 & 6.84 & 9.54 & 31.46 \\
\rowcolor{gray!8}
\cellcolor{white}\multirow{-4}{*}{ArXiv}
& \textbf{RoPE-Filter}
& \textbf{64.77} & \underline{26.10} & \textbf{74.26} & \textbf{12.77} & \textbf{8.67} & \underline{10.47} & \textbf{32.84} \\
\midrule

& LongAttn
& 64.35 & 25.95 & 74.94 & \underline{18.95} & \underline{8.00} & 10.31 & 33.75 \\
& LADM
& 63.86 & 25.90 & 74.87 & 16.99 & 6.33 & \underline{10.35} & 33.05 \\
& LongFilter
& \textbf{65.18} & \textbf{27.50} & \underline{74.95} & 17.96 & 6.84 & \textbf{11.73} & \underline{34.03} \\
\rowcolor{gray!8}
\cellcolor{white}\multirow{-4}{*}{Book}
& \textbf{RoPE-Filter}
& \underline{64.71} & \underline{27.23} & \textbf{75.66} & \textbf{20.26} & \textbf{8.33} & 10.24 & \textbf{34.41} \\
\midrule

& LongAttn
& 61.81 & 25.80 & \textbf{76.05} & 15.21 & 5.00 & \textbf{9.74} & 32.27 \\
& LADM
& 63.25 & 25.00 & 74.97 & 17.64 & 5.67 & 8.76 & 32.55 \\
& LongFilter
& \textbf{65.29} & \underline{26.40} & 74.57 & \textbf{18.30} & \underline{6.67} & \underline{8.86} & \underline{33.35} \\
\rowcolor{gray!8}
\cellcolor{white}\multirow{-4}{*}{CommonCrawl}
& \textbf{RoPE-Filter}
& \underline{64.50} & \textbf{28.20} & \underline{75.56} & \underline{18.08} & \textbf{8.67} & 8.51 & \textbf{33.92} \\
\midrule

& LongAttn
& 61.62 & 26.08 & \underline{75.00} & 14.64 & 6.72 & 9.82 & 32.31 \\
& LADM
& 63.27 & 25.43 & 74.26 & \underline{15.35} & 6.00 & \textbf{10.27} & 32.43 \\
& LongFilter
& \textbf{65.05} & \underline{26.58} & 74.26 & 14.96 & \underline{6.78} & \underline{10.04} & \underline{32.94} \\
\rowcolor{gray!8}
\cellcolor{white}\multirow{-4}{*}{\textbf{Avg.}}
& \textbf{RoPE-Filter}
& \underline{64.66} & \textbf{27.18} & \textbf{75.16} & \textbf{17.04} & \textbf{8.56} & 9.74 & \textbf{33.72} \\
\bottomrule
\end{tabular}%
}
\end{table}

\leavevmode

\noindent
Using Qwen3-8B-Base extended to $64$K with YaRN as the scoring model, we
compare models trained on data selected by different methods. As shown in
Table~\ref{tab:main-results}, \method achieves the highest overall score in
all three domains. To verify whether the gains in long-context capability come 
at the cost of short-context performance, we conduct an additional evaluation on the Book domain. 
The results show that \method improves long-context capability while maintaining
strong short-context performance (Appendix~\ref{app:short-evaluation}).

\subsection{Ablation Studies}
\label{sec:ablation}

\begin{table}[t]
    \centering
    \caption{Length distribution,  and scoring model ablations on Book.
    The first block uses Qwen3-8B-Base extended to $64$K with YaRN for scoring (except Random, which samples uniformly within each bin),
    splits the $10$B Book pool into five length bins
    ($64$K--$80$K, $80$K--$96$K, $96$K--$112$K, $112$K--$128$K, ${>}128$K),
    selects $320$M tokens per bin (1:1:1:1:1) for each method,
    and uses Llama-3-8B for continual pretraining.
    The second block uses Llama-3.1-8B for scoring and Llama-3-8B for continual pretraining.}
    \label{tab:ablation-scaling-book}
    \footnotesize
    \setlength{\tabcolsep}{3.5pt}
    \renewcommand{\arraystretch}{1.08}
    \begin{tabular}{@{}lccccccc@{}}
        \toprule
        \textbf{Method} & HELMET & LongBench v2 & RULER & MRCR v2
        & AA-LCR & LongProc & Overall \\
        \midrule
        \multicolumn{8}{c}{\textit{Length distribution ablation}} \\
        \midrule
        Random
        & 64.43 & 25.10 & \underline{75.45} & 16.74
        & 8.00 & 10.29 & 33.34 \\
        LongAttn
        & 65.02 & \underline{27.10} & 75.34 & 18.88
        & \textbf{10.33} & 9.43 & 34.35 \\
        LADM
        & 64.21 & 24.30 & 74.26 & 19.28
        & \underline{9.33} & \textbf{12.81} & 34.03 \\
        LongFilter
        & \underline{65.46} & \textbf{27.20} & 74.27 & \underline{20.28}
        & 9.00 & 11.73 & \underline{34.66} \\
        \addlinespace[2pt]
        \rowcolor{gray!10}
        \textbf{RoPE-Filter}
        & \textbf{65.47} & 26.80 & \textbf{75.57} & \textbf{21.89}
        & \underline{9.33} & \underline{11.82} & \textbf{35.15} \\
        \midrule   
        \multicolumn{8}{c}{\textit{Scoring model ablation}} \\
        \midrule
        LongAttn
        & 64.63 & 25.80 & 74.07 & 15.96
        & \underline{7.33} & 11.07 & 33.14 \\
        LADM
        & \underline{64.65} & 25.40 & \underline{75.33} & 16.32
        & \textbf{8.00} & 10.04 & 33.29 \\
        LongFilter
        & \textbf{64.96} & \underline{27.43} & \textbf{75.96}
        & \underline{17.01} & \underline{7.33} & \underline{11.22}
        & \underline{33.99} \\
        \addlinespace[2pt]
        \rowcolor{gray!10}
        \textbf{RoPE-Filter}
        & 64.28 & \textbf{28.20} & 74.58 & \textbf{20.61}
        & 6.67 & \textbf{11.50} & \textbf{34.31} \\
        \bottomrule
    \end{tabular}
\end{table}


\paragraph{Length Distribution Ablation.}

\begin{figure}[t]
    \centering
    \includegraphics[width=\linewidth]{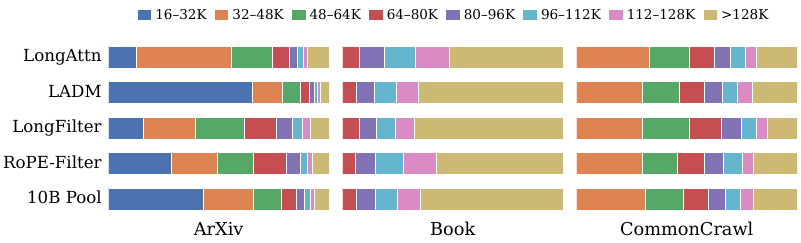}
    \caption{Proportion of tokens in each document-length bin among the $1.6$B tokens
    selected by each method, compared with the $10$B candidate pool, on ArXiv, Book, and
    CommonCrawl (left to right).}
    \label{fig:length-dist}
\end{figure}

Figure~\ref{fig:length-dist} shows the length distributions of the data
selected by each method in Table~\ref{tab:main-results} and of the $10$B candidate
pool, measured as the token share of each document-length bin. To rule out the potential effect of length
distribution, we fix it on Book by selecting $320$M tokens from each of five length
bins for every method. As shown in the first block of
Table~\ref{tab:ablation-scaling-book}, \method still maintains a clear advantage over all baselines. 


\paragraph{Scoring Model Ablation.}
The main results use Qwen3-8B-Base with training-free YaRN extension as the
scoring model. To further test the robustness of the scoring model choice, we
repeat the comparison with Llama-3.1-8B. As shown in Table~\ref{tab:ablation-scaling-book},
RoPE-Filter maintains its advantage over the other methods, demonstrating that our method generalizes across different scoring models.

\begin{figure}[t]
  \centering

  \begin{subfigure}[t]{0.98\linewidth}
    \centering
    \includegraphics[width=\linewidth]{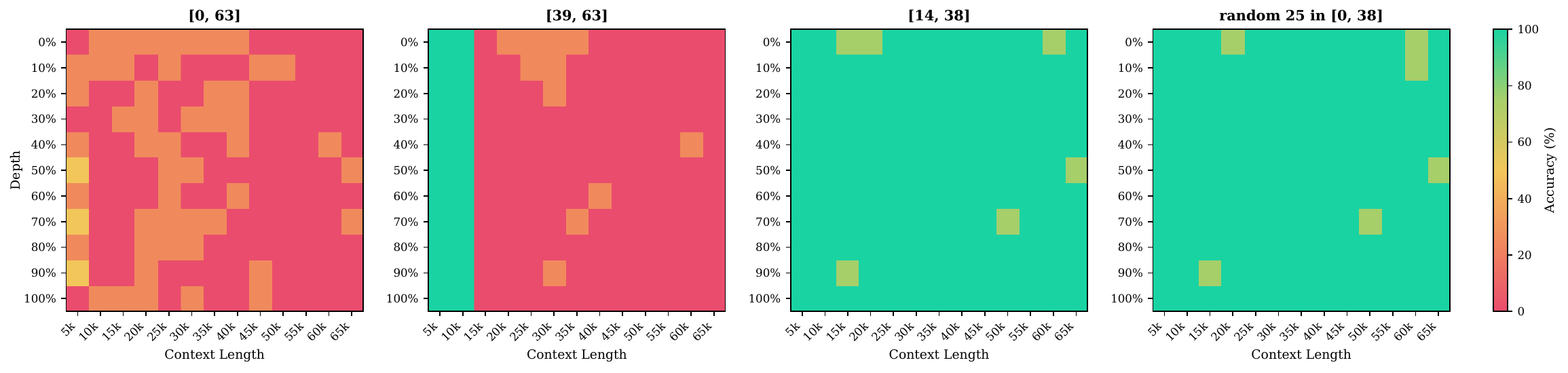}
    \caption{Llama-3.1-8B}
    \label{fig:niah-heatmap-llama}
  \end{subfigure}

  \vspace{0.8em}

  \begin{subfigure}[t]{0.98\linewidth}
    \centering
    \includegraphics[width=\linewidth]{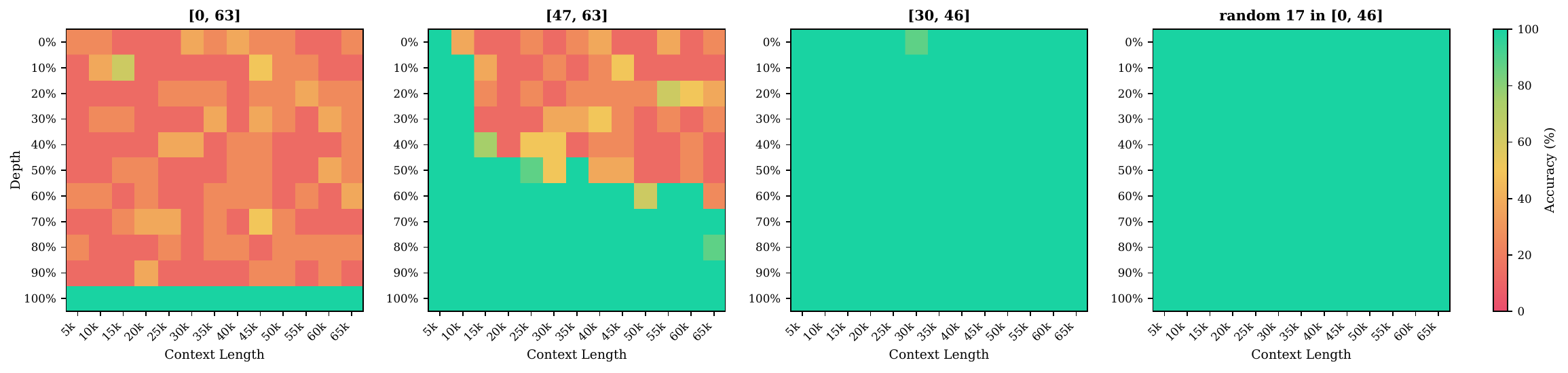}
    \caption{Qwen3-8B-Base YaRN}
    \label{fig:niah-heatmap-qwen}
  \end{subfigure}
    \caption{NIAH retrieval accuracy under RoPE frequency-band decay.
    Decaying all RoPE blocks $[0,63]$ largely destroys retrieval even at
    short context lengths of $5$K--$10$K.
    Decaying the predicted low-frequency band impairs long-range retrieval
    in both scoring models. Decaying an equal number of the nearest
    higher-frequency blocks or an equal number of randomly sampled
    higher-frequency blocks has little effect.}

  \label{fig:niah-heatmap}
\end{figure}

\paragraph{Frequency-Band Ablation.}
To further explain why RoPE-Filter is effective across scoring models, we evaluate the NIAH task
on Qwen3-8B-Base extended to $64$K with YaRN and Llama-3.1-8B at context lengths from $5$K to $65$K tokens. 
For each model, we apply the decay intervention to its corresponding low-frequency RoPE band,
$\mathcal{F}=[47,63]$ for Qwen3-8B-Base and $\mathcal{F}=[39,63]$ for Llama-3.1-8B. As controls, we decay the same
number of blocks selected randomly from the high-frequency region and the same
number of blocks immediately adjacent to the low-frequency band, namely
$[30,46]$ and $[14,38]$, respectively. We also decay all RoPE blocks $[0,63]$ as a frequency-agnostic control.
As shown in Figure~\ref{fig:niah-heatmap}, decaying the low-frequency blocks impairs
long-context retrieval in both models while largely preserving their short-context ability. 
In contrast, decaying all blocks destroys retrieval at almost all
lengths and depths, including short contexts, so it weakens the model
indiscriminately rather than targeting long-range dependence.
This result shows that the intervention in Section~\ref{sec:method:RoPE-Filter} selectively degrades long-context ability. 
Therefore, the relative PPL increase caused by the intervention
measures the strength of a document's long-range dependencies: a larger increase indicates stronger long-range dependence. 
Downstream results with different decayed RoPE block sets in Table~\ref{tab:ablation-decay-band} further support this conclusion.

\begin{table}[t]
    \centering
    \caption{Downstream results on the Book domain using Qwen3-8B-Base
    extended to $64$K with YaRN as the scoring model. Each row applies
    RoPE-Filter decay to a different low-frequency band defined by its boundary block.
    The $[0,63]$ row decays all RoPE blocks.}
    \label{tab:ablation-decay-band}
    \footnotesize
    \setlength{\tabcolsep}{3.5pt}
    \renewcommand{\arraystretch}{1.08}
    \begin{tabular}{@{}cccccccc@{}}
        \toprule
        Block set
        & HELMET & LongBench v2 & RULER & MRCR-v2
        & AA-LCR & LongProc & Overall \\
        \midrule
        $[45,63]$
        & 64.74 & 27.40 & 75.52 & 16.21
        & 6.67 & 11.10 & 33.61 \\
        $[47,63]\rlap{$^{\star}$}$
        & 64.71 & 27.23 & 75.66 & 20.26
        & 8.33 & 10.24 & \textbf{34.41} \\
        $[50,63]$
        & 64.37 & 25.90 & 76.20 & 16.89
        & 10.33 & 11.72 & 34.24 \\
        $[30,46]$
        & 65.36 & 27.90 & 74.77 & 17.47
        & 7.00 & 9.22 & 33.62 \\
        $[0,63]$
        & 63.46 & 26.20 & 74.60 & 14.94
        & 9.33 & 9.26 & 32.97 \\
        \bottomrule
    \end{tabular}
\end{table}

\section{Conclusion}
We introduce FSG to show that low-frequency RoPE bands dominate long-range attention selection, with their active boundary approximately predicted by a phase-based criterion. Based on this finding, RoPE-Filter applies distance-dependent decay to low-frequency contributions for training-free data selection, consistently improving long-context performance across domains and scoring models while preserving competitive short-context performance.

\subsection*{AI Use Statement}
Generative AI tools were used to assist with writing and implementation,
as well as information retrieval and discovery, including finding related work.
Specifically, these tools were used to improve the clarity and readability of
text written by the authors, assist with LaTeX formatting, and support routine
programming tasks such as code completion and debugging.
The research ideas, methodological design, experimental setup, and
interpretation of results were developed entirely by the authors without AI
assistance. All AI-assisted text and code were reviewed and verified by the
authors, who take full responsibility for the final paper, implementation, and
reported results.

\subsection*{Reproducibility Statement}
We provide detailed descriptions of RoPE-Filter and the experimental pipeline in
the main text and appendices, including the frequency-band selection criterion,
long-range attention intervention, document scoring procedure, data
construction, sequence packing, training configuration, and evaluation
protocols. We compare all data-selection methods using the same candidate pools,
selection budgets, short-data mixtures, packing strategy, and training
configurations. We also report the relevant model settings, hyperparameters,
hardware configuration, random seeds, and benchmark details.

\bibliography{iclr2027_conference}
\bibliographystyle{iclr2027_conference}

\clearpage
\appendix
\clearpage

\section{Mechanistic Analysis of FSG}
\label{app:fsg-mechanism}

\subsection{Head-level FSG on Additional Models}
\label{app:head-fsg-more-models}

\begin{figure}[htbp]
  \centering

  \begin{subfigure}[t]{0.98\linewidth}
    \centering
    \includegraphics[width=\linewidth]{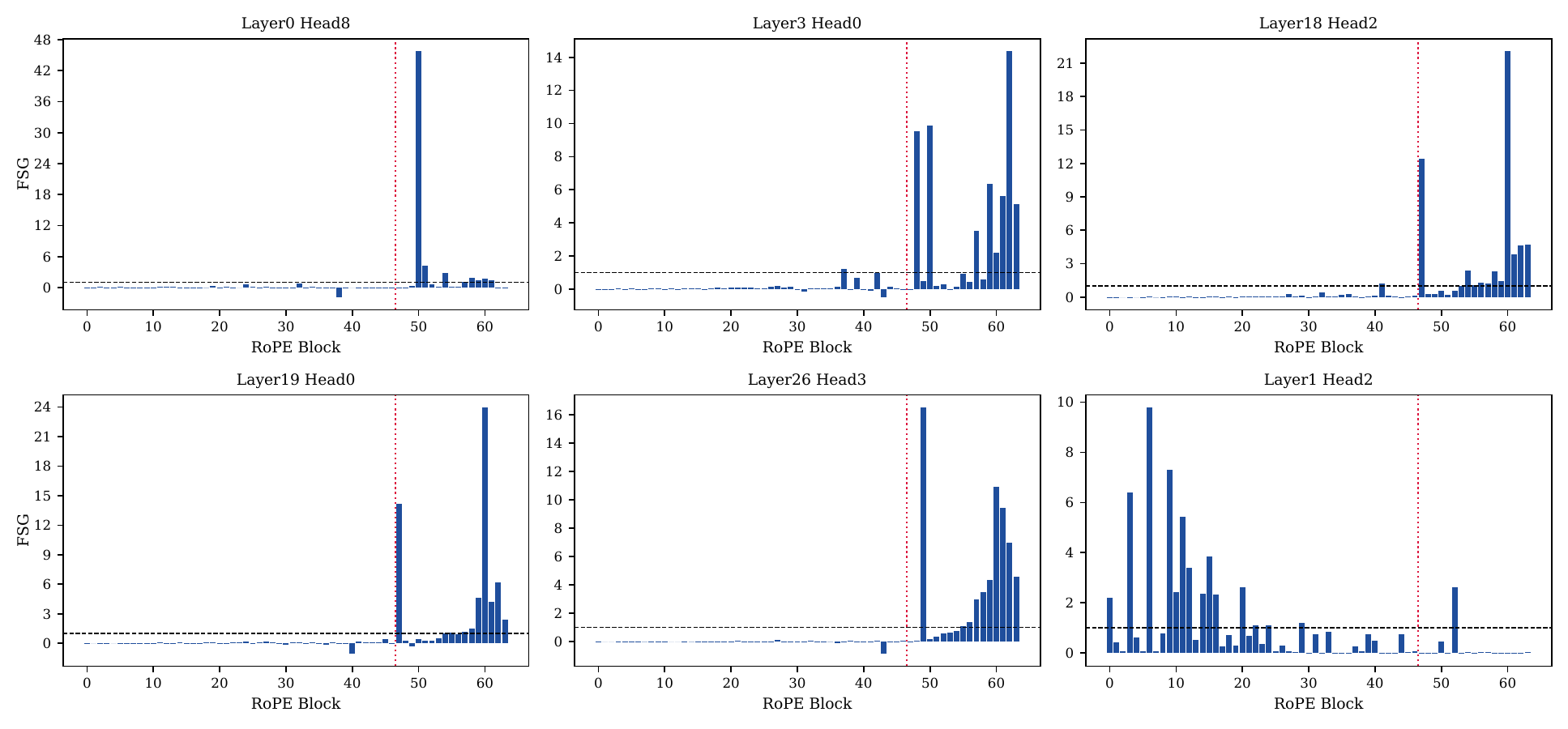}
    \caption{Qwen3-0.6B-Base}
    \label{fig:head_fsg_qwen06b}
  \end{subfigure}

  \vspace{0.8em}

  \begin{subfigure}[t]{0.98\linewidth}
    \centering
    \includegraphics[width=\linewidth]{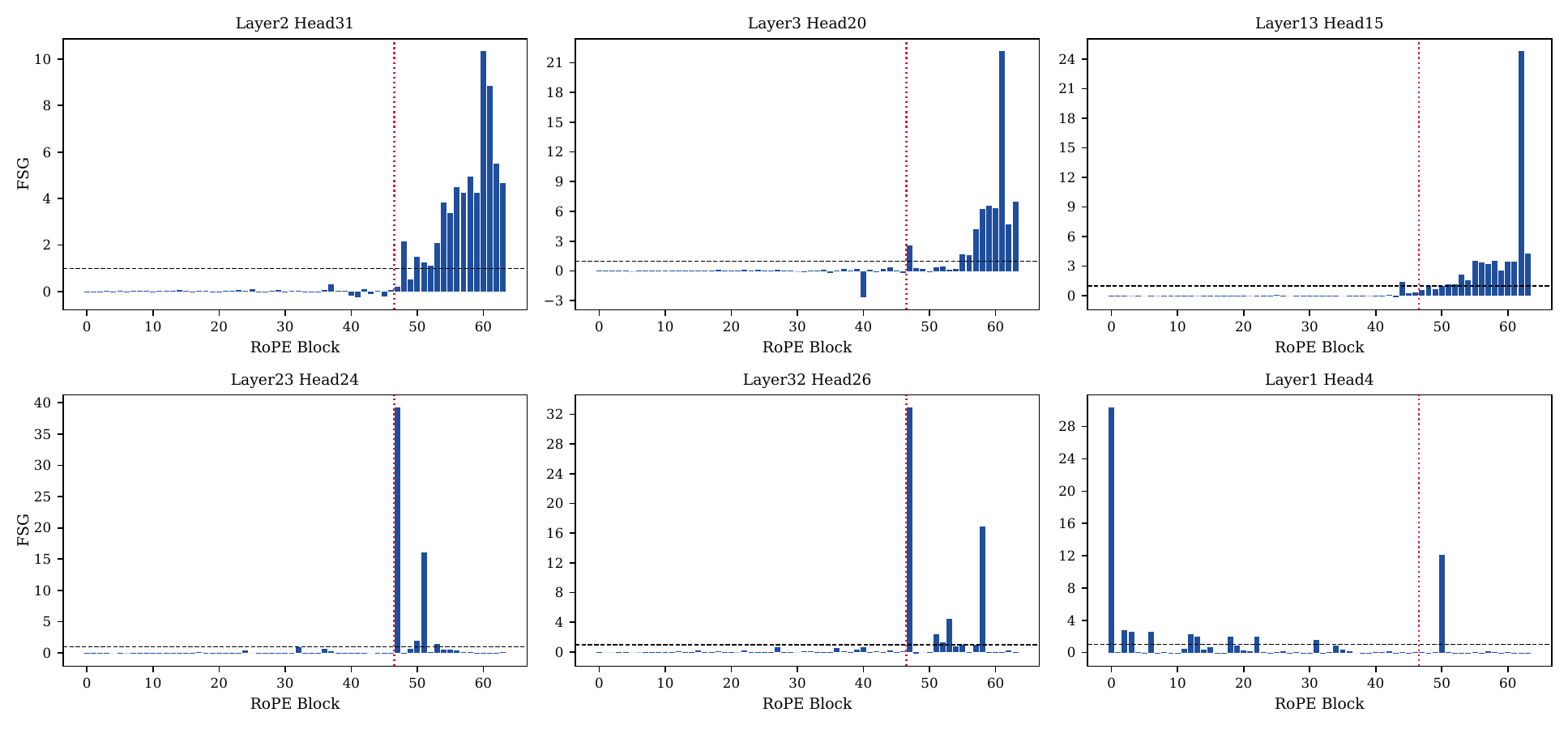}
    \caption{Qwen3-8B-Base}
    \label{fig:head_fsg_qwen8b}
  \end{subfigure}
    \caption{Per-head FSG spectra of Qwen3-0.6B-Base and Qwen3-8B-Base at
    $\Delta\!\approx\!64$K. Bars are $\hat{s}_r$ per RoPE block. The dashed line
    marks equal contribution ($\hat{s}_r\!=\!1$) and the dotted line marks the
    half-rotation boundary $r^{*}\!=\!47$. In both models, over $90\%$ of the
    heads concentrate their FSG mass in the low-frequency region
    $r\!\ge\!r^{*}$. The first five heads in each of (a) and (b) are
    representative of these heads, and the last panel in each is a rare
    exception.}

  \label{fig:head_fsg_qwen}
\end{figure}

We apply the per-head analysis of Figure~\ref{fig:head_fsg} to Qwen3-0.6B-Base and Qwen3-8B-Base under their native RoPE configurations (without YaRN). As in Llama-3.1-8B, over 90\% of the attention heads in both models exhibit FSG concentrated in low-frequency blocks (Figure~\ref{fig:head_fsg_qwen}), and the active region begins at approximately block $47$. This observed boundary agrees with the estimate given by Eq.~\ref{eq:rstar}, with $b=10^{6}$, $d=128$, and $T=64$K shared by both models,

\begin{equation}
    r^{*}(T)
    =
    \left\lceil
    \frac{d}{2}\cdot\frac{\ln(T/\pi)}{\ln b}
    \right\rceil
    =
    \left\lceil
    64\cdot\frac{\ln(65536/\pi)}{\ln 10^{6}}
    \right\rceil
    =
    47 .
    \label{eq:qwen_boundary}
\end{equation}

The half-rotation criterion thus predicts the head-level active region
across model families and sizes without model-specific probing, indicating
that the low-frequency FSG concentration pattern exploited by RoPE-Filter
generalizes across different LLMs.

\subsection{Per-Head FSG Before and After YaRN}
\label{app:yarn-frequency-boundary}

We probe Qwen3-0.6B-Base and Qwen3-8B-Base before and after
training-free YaRN extension from their native $32$K context to $64$K.
Both models are evaluated at $T=64$K. Interestingly, the low-frequency
FSG concentration observed under the original RoPE configuration remains
largely unchanged after YaRN extension. This observation suggests that
the low-frequency FSG distribution may be formed during training. Since
training-free YaRN changes the positional encoding without updating the
model parameters, the associated frequency boundary is nearly preserved
after extension. Based on this stability before and after YaRN, for
Qwen3-8B-Base extended to $64$K with training-free YaRN, we estimate the boundary using the original RoPE configuration (Eq.~\ref{eq:qwen_boundary}).

\begin{figure}[htbp]
  \centering

  \begin{subfigure}[t]{0.98\linewidth}
    \centering
    \includegraphics[
      width=\linewidth,
      keepaspectratio
    ]{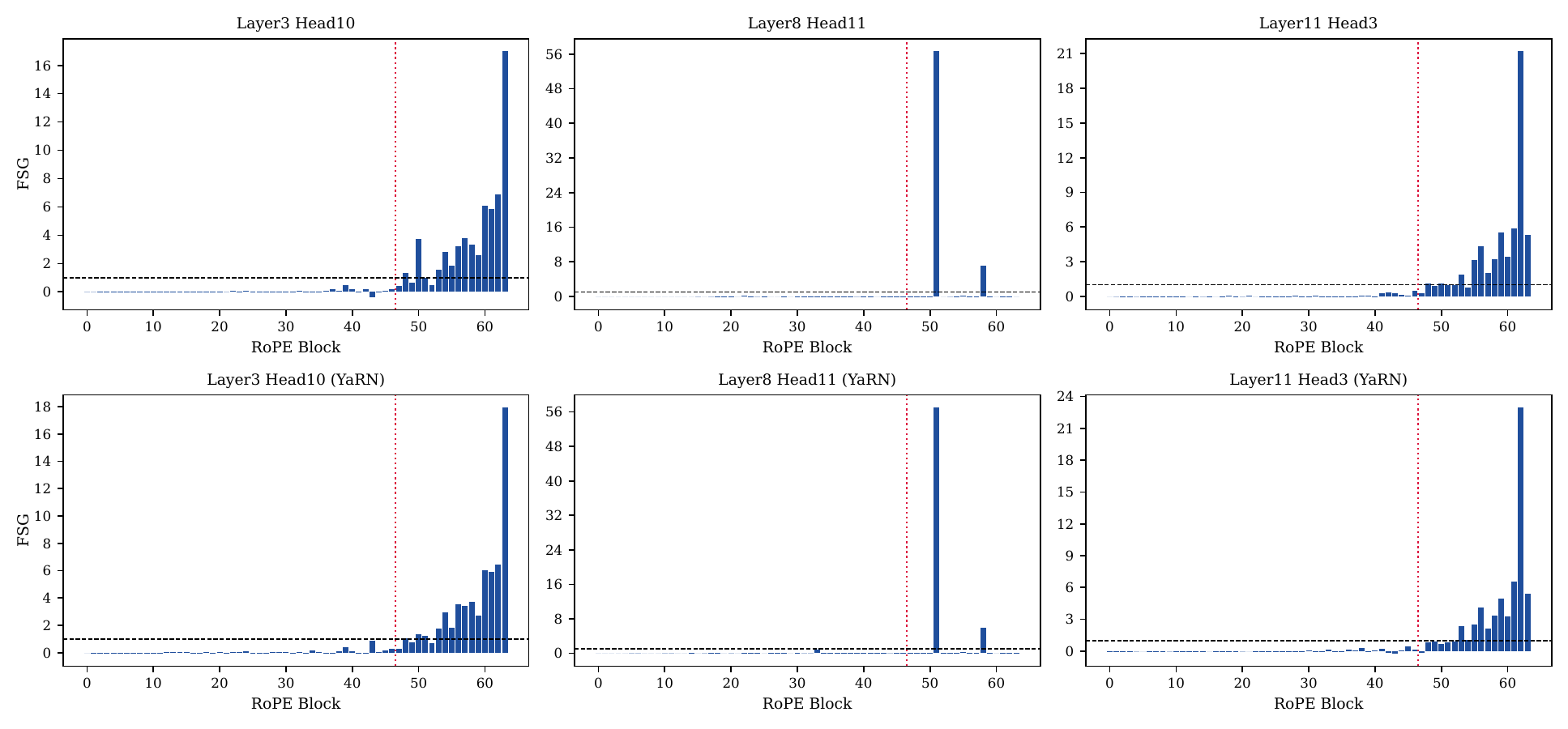}
    \caption{Qwen3-0.6B-Base}
    \label{fig:qwen06b-yarn-heads}
  \end{subfigure}

  \vspace{0.8em}

  \begin{subfigure}[t]{0.98\linewidth}
    \centering
    \includegraphics[
      width=\linewidth,
      keepaspectratio
    ]{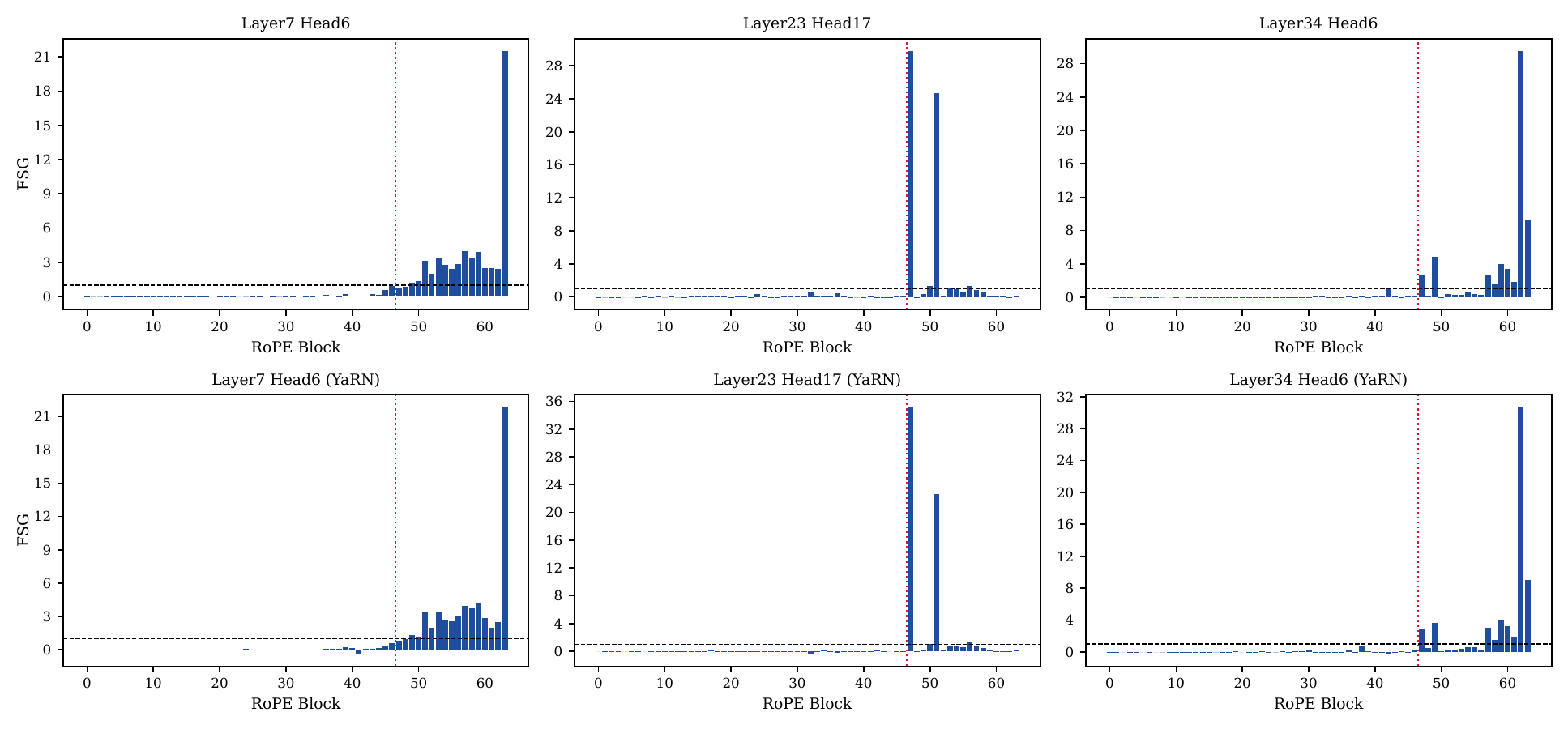}
    \caption{Qwen3-8B-Base}
    \label{fig:qwen8b-yarn-heads}
  \end{subfigure}

  \caption{
  Per-head FSG spectra before and after training-free YaRN extension from
  $32$K to $64$K. The upper row in each subfigure shows the model under its
  original RoPE configuration, while the lower row shows the corresponding
  YaRN-extended model. The red dotted line marks the estimated boundary
  $r^{*}=47$. The low-frequency concentration and the boundary remain
  largely unchanged after YaRN extension for both models.
  }
  \label{fig:head-fsg-yarn}
\end{figure}

\section{short-context evaluation on the Book Domain}
\label{app:short-evaluation}

We additionally evaluate short-context capabilities on the Book domain after
continued pretraining on data selected by each method. The evaluation covers
instruction following, general reasoning, mathematical problem solving,
scientific question answering, and broad knowledge understanding. As shown in
Table~\ref{tab:book-short-results}, \method achieves the highest aggregate
score across the five benchmarks. Although different methods perform best on
individual tasks, \method obtains the strongest overall short-context score,
indicating that its long-context gains do not require a substantial loss in
short-context capabilities.

\begin{table}[hbp]
\centering
\caption{Short-context evaluation on the Book domain. Qwen3-8B-Base
extended to $64$K with YaRN is used as the scoring model. The best result
in the Overall column is shown in \textbf{bold}.}
\label{tab:book-short-results}
\small
\setlength{\tabcolsep}{4pt}
\renewcommand{\arraystretch}{1.18}
\begin{tabular}{@{}lcccccc@{}}
\toprule
\textbf{Method}
& \textbf{IFEval}
& \textbf{BBH}
& \textbf{GSM8K}
& \textbf{GPQA}
& \textbf{MMLU-Pro}
& \textbf{Overall} \\
\midrule
LongAttn
& 38.82 & 58.14 & 33.21 & 29.04 & 31.99 & 38.24 \\
LADM
& 37.34 & 58.66 & 34.95 & 26.77 & 33.13 & 38.17 \\
LongFilter
& 38.63 & 58.89 & 34.95 & 27.78 & 28.57 & 37.76 \\
\rowcolor{gray!8}
\textbf{RoPE-Filter}
& 36.97 & 58.82 & 35.18 & 28.54 & 31.94 & \textbf{38.29} \\
\bottomrule
\end{tabular}
\end{table}

\section{Case Study: High- and Low-Scoring Documents}
\label{app:case-study}

\begin{figure}[p]
    \centering
    \includegraphics[width=\linewidth]{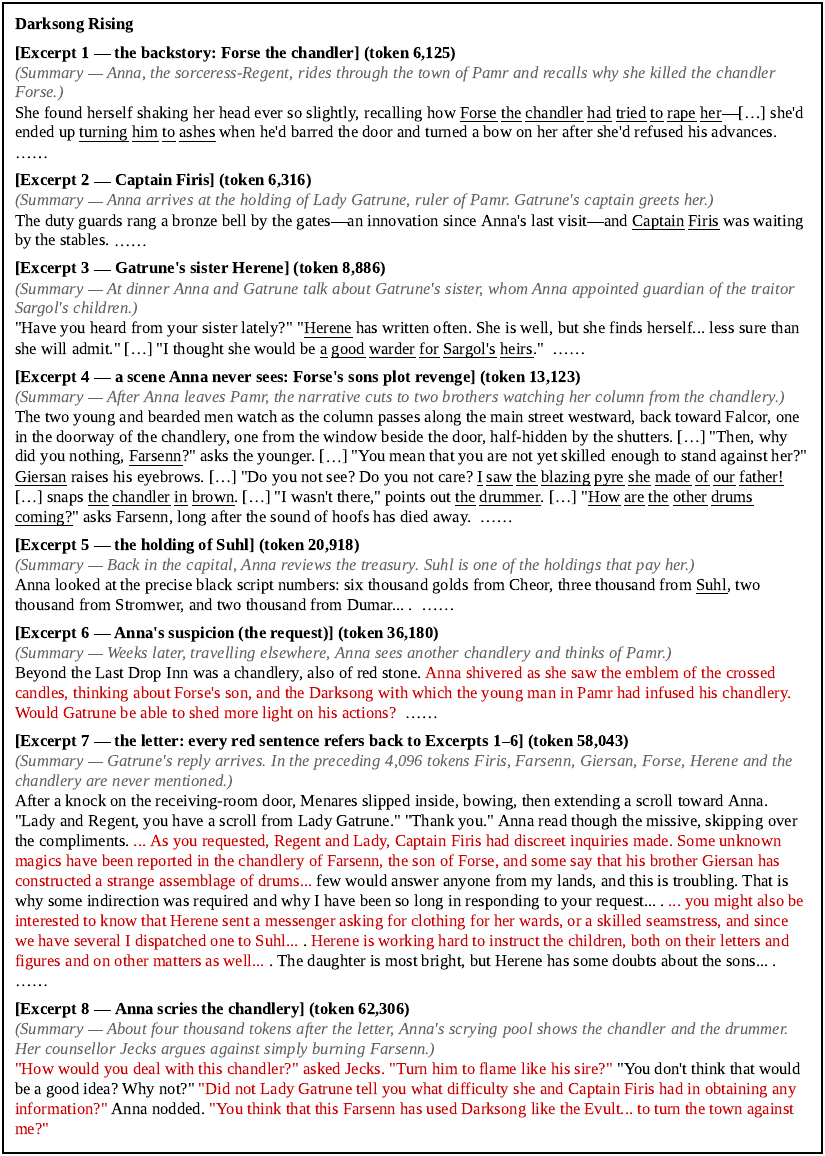}
    \caption{Excerpts from a high-scoring book, \emph{Darksong Rising} (L. E. Modesitt Jr.), scored with Qwen3-8B-Base extended to 64K via YaRN. Numbers give the position of each excerpt's first token. Red: sentences whose required information does not appear in the preceding $4$K tokens. The document achieves $S(X)=0.061$, while $S_{\mathrm{red}}=0.780$ on the $247$ red tokens in Excerpts 6--8.}
    \label{fig:highcase}
\end{figure}

\begin{figure}[p]
    \centering
    \includegraphics[width=\linewidth]{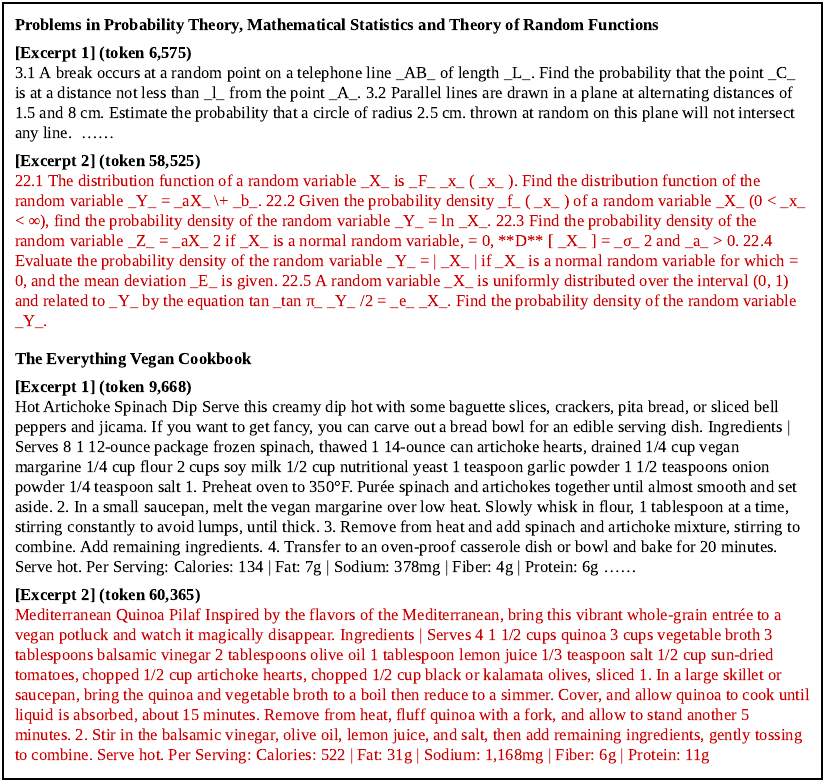}
    \caption{Excerpts from two low-scoring books, \emph{Problems in Probability Theory, Mathematical Statistics and Theory of Random Functions} (A. A. Sveshnikov) and \emph{The Everything Vegan Cookbook}, scored with Qwen3-8B-Base extended to 64K via YaRN. Numbers give the position of each excerpt's first token. The documents achieve $S(X)=0.014$ and $0.025$, with $S_{\mathrm{red}}=0.024$ and $0.015$, respectively.}
    \label{fig:lowcase}
\end{figure}

Figure~\ref{fig:highcase} presents a high-scoring example, \emph{Darksong Rising}. The italicized ``Summary'' lines are explanatory annotations added by us, not part of the original text. The red passages rely on underlined information about characters, events, and places introduced earlier but absent from the preceding $4$K tokens, illustrating long-range dependencies. In particular, the letter beginning at token $58{,}043$ refers to information scattered across earlier excerpts without restating it. \emph{Darksong Rising} scores $S(X)=0.061$. Restricting the token set $\mathcal{T}_D$ in Eq.~\ref{eq:ppl} to the $247$ red tokens in Excerpts 6--8 gives $S_{\mathrm{red}}=0.780$. Figure~\ref{fig:lowcase} shows two low-scoring examples, \emph{Problems in Probability Theory, Mathematical Statistics and Theory of Random Functions} and \emph{The Everything Vegan Cookbook}. Their exercises and recipes are self-contained and largely independent of one another. At comparable token positions, the selected red passages achieve $S_{\mathrm{red}}=0.024$ and $0.015$, while the documents score $S(X)=0.014$ and $0.025$, respectively. Thus, RoPE-Filter concentrates its score on tokens whose prediction requires distant context, identifying and quantifying long-range dependencies in long documents.

\begin{figure}[t]
    \centering
    \includegraphics[width=\linewidth]{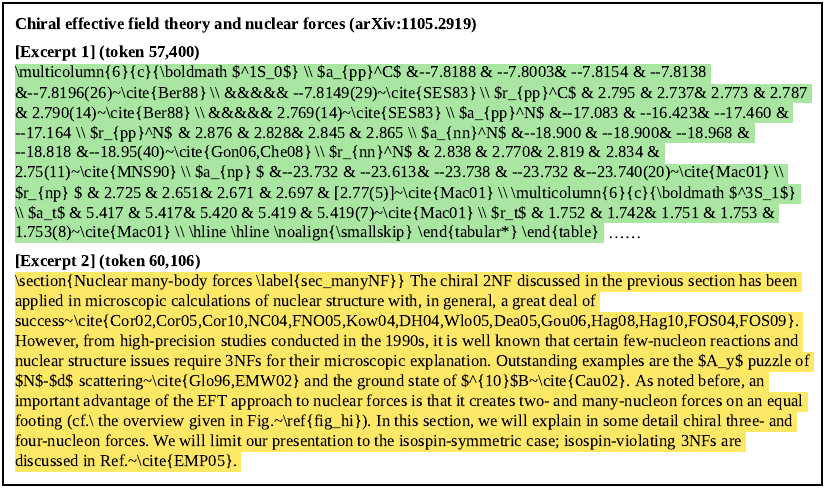}
    \caption{Two segments from the same arXiv document, \emph{Chiral effective field theory and nuclear forces} (arXiv:1105.2919), scored with Qwen3-8B-Base extended to 64K via YaRN. Numbers give the position of each excerpt's first token. Green: a locally predictable numerical table with $S_{\mathrm{green}}=0.033$. Yellow: the opening of a section that recalls concepts introduced about $38$K tokens earlier, with $S_{\mathrm{yellow}}=0.969$. The document achieves $S(X)=0.037$.}
    \label{fig:withindoc}
\end{figure}

We further examine score variation within a single document. Figure~\ref{fig:withindoc} shows two segments from the arXiv review \emph{Chiral effective field theory and nuclear forces} (arXiv:1105.2919). The green segment is a numerical table whose entries are locally predictable, yielding $S_{\mathrm{green}}=0.033$. The yellow segment begins a section that recalls the three-nucleon forces framework and related concepts introduced about $38$K tokens earlier, yielding $S_{\mathrm{yellow}}=0.969$. The whole document scores $S(X)=0.037$, showing that the score also concentrates on long-range-dependent segments within a document.

\section{Training Details and Additional Analyses}
\label{app:training-full}

This section documents the full continued-pretraining (CPT) and
instruction-tuning (SFT) setup used in our experiments, together with several
ablations that justify our main design choices: the long-to-short data ratio and
the training-token budget. Unless otherwise stated,
all reported numbers use the setup in Appendix~\ref{app:train-config}.

\subsection{Data Construction and Mixture}
\label{app:data-construction}

We construct the continued-pretraining corpus from three SlimPajama
domains: ArXiv, Book, and CommonCrawl. Because the three domains have different
length distributions, we use a per-domain length threshold ($16$K, $64$K, and
$32$K tokens for ArXiv, Book, and CommonCrawl, respectively) to separate long
documents from short documents within each domain. For every domain we sample a
$10$B-token pool of long documents and a fixed set of short documents.

Data selection is applied only to the long documents: each method
ranks the $10$B-token long-document pool of a domain and keeps the top
$1.6$B tokens. The short documents are shared across methods and fixed to
$0.4$B tokens per domain (one short set per domain). The selected long data and
the fixed short data are then combined at an $8{:}2$ ratio into a $2$B-token
per-domain training set (Table~\ref{tab:data-mixture}). This isolates the
effect of the selection method, since the only variable across runs is which
long documents enter training.

The selected long documents and the fixed short documents are mixed
upstream into one per-domain training file before offline packing. The resulting
packed cache is then used directly for training.

\begin{table}[hbp]
\centering
\small
\setlength{\tabcolsep}{8pt}
\renewcommand{\arraystretch}{1.15}
\caption{Per-domain data construction. Selection is applied only to long
documents. Short documents are shared and fixed. The long:short token ratio is
$8{:}2$, giving $2$B tokens per domain.}
\label{tab:data-mixture}
\begin{tabular}{@{}lccccc@{}}
\toprule
\textbf{Domain} & \textbf{Long thresh.} & \textbf{Long pool}
& \textbf{Selected long} & \textbf{Fixed short} & \textbf{Total} \\
\midrule
ArXiv       & $16$K & $10$B & $1.6$B & $0.4$B & $2.0$B \\
Book        & $64$K & $10$B & $1.6$B & $0.4$B & $2.0$B \\
CommonCrawl & $32$K & $10$B & $1.6$B & $0.4$B & $2.0$B \\
\bottomrule
\end{tabular}
\end{table}

\subsection{Sequence Packing with Best-Fit Decreasing}
\label{app:packing}

Each document is tokenized and wrapped with the model's BOS/EOS tokens,
then routed by length. A document longer than the $128$K window is cut into
consecutive full-window blocks. Each such block becomes its own training
sequence, and the trailing remainder is kept only if it is at least
$10{,}240$ tokens, in which case it re-enters the packing pool (otherwise it is
dropped). All documents no longer than the window, together with the recycled
remainders, form the packing pool.

We pack the pool into $128$K ($131{,}072$-token) sequences using
Best-Fit-Decreasing (BFD) packing~\citep{bfd}: documents are sorted by length
in decreasing order, and each is placed into the bin whose remaining capacity
is smallest among those that can still hold it; if none can, a new bin is
opened. BFD never splits a document to fill a bin, preferring to leave padding,
which yields a high token fill rate ($>0.94$ in every domain) while keeping each
document intact.

Within a packed sequence, documents are kept mutually independent. We
restart the position IDs at zero for every document and apply a block-diagonal
attention mask, so each token attends only to earlier tokens within the
same document and never across a document boundary. This follows the
document-masked packing used by ProLong~\citep{prolong_train} and prevents
positional and attention signals from leaking between co-packed documents. To
align with context parallelism, each document is padded to a multiple of
$2\times\mathrm{CP}=8$ tokens with the end-of-sequence token. The loss label of
every padding position is set to $-100$, as is the label of the first token of
each document, which masks the boundary loss under the standard causal
label shift.

\subsection{Run-to-Run Stability (Noise Floor)}
\label{app:stability}

To interpret the ablations that follow, we first quantify how much of the
observed score movement is simply run-to-run noise. We repeat the full
Llama-3-8B CPT${+}$SFT pipeline with three different random seeds
($\{1,2,42\}$) using the same fixed $1$B data subset and the same
non-budget hyper-parameters as Appendix~\ref{app:train-config}, and evaluate each run on the
six long-context tasks. Across the three seeds the long-context composite spans a 
range of only $0.17$ points (std.\ $0.09$) in Table~\ref{tab:stability}, and it is
more stable than any of the six benchmarks it averages. Aggregating over six
tasks cancels most of the per-task noise, so we use the composite score to compare ablation settings.
With only three seeds, we regard the range as a more reliable measure of run-to-run noise than the standard deviation.

We use this noise floor as the reference for interpreting the following ablations.
The effects we rely on are substantially larger than this noise floor: the
$1\!\to\!2$B budget step lifts the long-context composite by $+1.93$
($11\times$ the range, Appendix~\ref{app:budget-ablation}) and moving from a
pure-long mixture to $8{:}2$ lifts it by $+2.33$ ($14\times$,
Appendix~\ref{app:ratio-ablation}), while \method outperforms the strongest
baseline of each domain in Table~\ref{tab:main-results} by approximately $+1.14$ on ArXiv,
$+0.38$ on Book, and $+0.57$ on CommonCrawl, an average margin of about $+0.69$
that is still about $4\times$ the range.
Because these runs share the training and evaluation pipeline of all
experiments, we treat differences larger than twice this range as stable
gains rather than seed-to-seed noise.

\begin{table}[hbp]
\centering
\footnotesize
\setlength{\tabcolsep}{6pt}
\renewcommand{\arraystretch}{1.15}
\caption{Run-to-run stability of the Llama-3-8B CPT${+}$SFT pipeline: three
repeats under an identical configuration, varying only the random seed. We report
the long-context composite only---the mean of the six long-context tasks, matching
the convention of Table~\ref{tab:main-results}. Range is max$-$min across the three seeds.}
\label{tab:stability}
\begin{tabular}{@{}lccc@{\hspace{2.2em}}ccc@{}}
\toprule
& \textbf{Seed $1$} & \textbf{Seed $2$} & \textbf{Seed $42$}
& \textbf{Mean} & \textbf{Range} & \textbf{Std.\ dev.} \\
\midrule
Long-context Avg. & $32.74$ & $32.57$ & $32.61$ & $32.64$
& $\mathbf{0.17}$ & $\mathbf{0.09}$ \\
\bottomrule
\end{tabular}
\end{table}

\subsection{Long-to-Short Ratio Ablation}
\label{app:ratio-ablation}

Following ProLong~\citep{prolong_train}, we mix short documents into
the long-context training corpus to mitigate catastrophic forgetting
of short-context capabilities while potentially further improving
long-context performance. To examine this effect, we conduct an
ablation over the long-to-short token ratio and evaluate both
long- and short-context performance (Table~\ref{tab:ratio-ablation}).
We adopt a fixed ratio of $8{:}2$ for all main experiments, without method-specific tuning.

When continually pretraining Llama-3-8B-Base with a fixed budget of $2$B
tokens per domain, the $8{:}2$ mixture achieves the highest short-context
and overall scores among the ratios evaluated. Consistent with ProLong,
increasing the proportion of short documents also improves long-context
performance, albeit with diminishing returns. Allocating $20\%$ of the
token budget to short documents improves the long-context score by $2.33$
points over training exclusively on long documents. Increasing this
proportion to $40\%$ yields only a further $0.35$-point gain, while
reducing both short-context and overall performance. We therefore adopt
the $8{:}2$ mixture, which best balances long- and short-context
performance, for all data-selection methods in our experiments.

\begin{table}[hbp]
\centering
\small
\setlength{\tabcolsep}{6pt}
\renewcommand{\arraystretch}{1.15}
\caption{Effect of the long-to-short token ratio when continually pretraining
Llama-3-8B-Base with $2$B tokens per domain under the $128$K CPT${+}$SFT pipeline.
Long Avg.\ is the mean of six long-context tasks (HELMET, LongBench~v2, RULER,
MRCR-v2, AA-LCR, LongProc), computed in the same way as the Overall column of
Table~\ref{tab:main-results}. Short Avg.\ is the mean of five short-context tasks
(IFEval, BBH, GSM8K, GPQA, MMLU-Pro), and Overall is the mean of Long Avg.\ and
Short Avg. The best result in each column is in \textbf{bold}.}
\label{tab:ratio-ablation}
\begin{tabular}{@{}lccc@{}}
\toprule
\textbf{Long:Short} & \textbf{Long Avg.} & \textbf{Short Avg.} & \textbf{Overall} \\
\midrule
$10{:}0$ & $32.85$ & $40.07$ & $36.46$ \\
$8{:}2$  & $35.18$ & $\mathbf{40.44}$ & $\mathbf{37.81}$ \\
$6{:}4$  & $\mathbf{35.53}$ & $39.65$ & $37.59$ \\
\bottomrule
\end{tabular}
\end{table}

\subsection{Training-Budget Ablation}
\label{app:budget-ablation}
\begin{figure}[hbp]
    \centering
    \includegraphics[width=\linewidth]{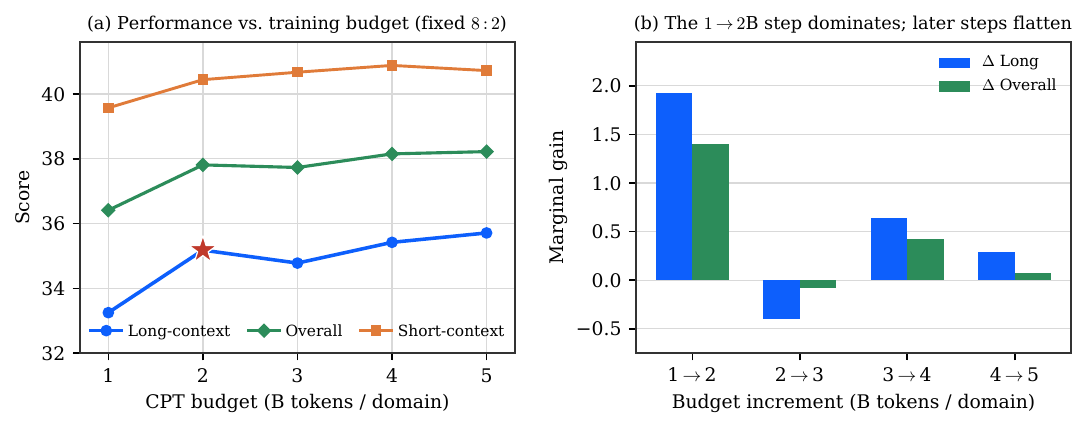}
    \caption{Effect of the per-domain CPT budget on Llama-3-8B-Base under the
    $128$K CPT${+}$SFT pipeline with a fixed $8{:}2$ long-to-short token ratio.
    \textbf{(a)} Long-context average, short-context average, and overall score versus the CPT budget. The red
    star and dashed line mark our default budget of $2$B, at the knee of the curve.
    \textbf{(b)} Change in each score per additional $1$B tokens. The
    $1\!\to\!2$B step gives the largest gain. Exact values are listed in Table~\ref{tab:budget-ablation}.}   
    \label{fig:budget-ablation}
\end{figure}

We use a continued-pretraining budget of $2$B tokens per domain in all
experiments. To examine this choice, we vary the budget from $1$B to $5$B
tokens with the $8{:}2$ mixture fixed, apply the same SFT to each resulting
model, and report both long- and short-context performance in
Table~\ref{tab:budget-ablation} and Figure~\ref{fig:budget-ablation}.

The scaling curve exhibits a clear knee at $2$B tokens per domain.
Increasing the budget from $1$B to $2$B yields the largest gains across
the sweep, raising the long-context average from $33.25$ to $35.18$
($+1.93$) and the overall score from $36.41$ to $37.81$ ($+1.40$).
The long-context gain is approximately $11\times$ the range of the
long-context average across three seeds ($0.17$) reported in
Appendix~\ref{app:stability}.
Beyond $2$B, marginal gains diminish substantially: each subsequent
$1$B-token increase, from $2$B to $5$B, changes the long-context average
by at most $0.64$ points and the overall score by at most $0.42$ points in
absolute terms, with the long-context average even declining slightly from
$2$B to $3$B ($-0.40$).
Increasing the budget from $2$B to $5$B requires $2.5\times$ the CPT
compute but improves the overall score by only $0.41$ points.
Thus, the $2$B budget captures $78.5\%$ of the long-context improvement
observed from $1$B to $5$B at just $40\%$ of the maximum CPT budget.
We also expect this budget to be sufficient to reveal performance
differences among data-selection methods while limiting the risk of
overfitting to a fixed pool of long documents.
We therefore adopt $2$B tokens per domain for all main experiments
as a favorable trade-off between computational cost and performance.

\begin{table}[hbp]
\centering
\small
\setlength{\tabcolsep}{10pt}
\renewcommand{\arraystretch}{1.15}
\caption{Effect of the per-domain CPT budget on Llama-3-8B-Base under
the $128$K CPT${+}$SFT pipeline with a fixed $8{:}2$ long-to-short
token ratio. Long Avg.\ is the mean over six long-context benchmarks
(HELMET, LongBench~v2, RULER, MRCR-v2, AA-LCR, and LongProc),
following Table~\ref{tab:main-results}. Short Avg.\ is the mean
over five short-context benchmarks (IFEval, BBH, GSM8K, GPQA,
and MMLU-Pro). Overall is the mean of Long Avg.\ and Short Avg.
The $1\!\to\!2$B step gives the largest gain, and gains beyond $2$B
diminish. \textbf{Bold} marks our default budget of $2$B tokens.}
\label{tab:budget-ablation}
\begin{tabular}{@{}lccc@{}}
\toprule
\textbf{CPT budget} & \textbf{Long Avg.} & \textbf{Short Avg.} & \textbf{Overall} \\
\midrule
$1$B          & $33.25$ & $39.57$ & $36.41$ \\
$2$B (default) & $\mathbf{35.18}$ & $\mathbf{40.44}$ & $\mathbf{37.81}$ \\
$3$B          & $34.78$ & $40.67$ & $37.73$ \\
$4$B          & $35.42$ & $40.88$ & $38.15$ \\
$5$B          & $35.71$ & $40.72$ & $38.22$ \\
\bottomrule
\end{tabular}
\end{table}

\subsection{Training Configuration}
\label{app:train-config}

We use Llama-3-8B-Base as the training model. The scoring model is separate and does not determine the training recipe.
We extend the training context to $128$K through continued pretraining,
followed by instruction tuning. Training uses MS-Swift with a Megatron backend. 
Before continued pretraining we set the RoPE base to $\theta=2\times10^{8}$ (ABF),
following NExtLong~\citep{nextlong}. Tables~\ref{tab:cpt-hparams} and
\ref{tab:sft-hparams} summarize the training settings.

\begin{table}[hbp]
\centering
\small
\setlength{\tabcolsep}{10pt}
\renewcommand{\arraystretch}{1.2}
\caption{Hyper-parameters for continually pretraining Llama-3-8B-Base on the
data selected by each method. All methods share these settings.}
\label{tab:cpt-hparams}
\begin{tabular}{@{}lc@{}}
\toprule
\textbf{Hyper-parameter} & \textbf{Value} \\
\midrule
Packing window (nominal)    & $131{,}072$ ($128$K) \\
RoPE base $\theta$        & $2\times10^{8}$ (ABF) \\
Training budget           & $2$B tokens / domain \\
Global batch size         & $8$ seq ($\approx 1$M tokens) \\
Micro batch size          & $1$ \\
Peak learning rate        & $8\times10^{-6}$ \\
Min learning rate         & $8\times10^{-7}$ \\
LR schedule               & cosine \\
Warmup ratio              & $10\%$ \\
Optimizer                 & AdamW ($\beta_1{=}0.9,\beta_2{=}0.95$) \\
Weight decay              & $0.1$ \\
Gradient clipping         & $1.0$ \\
Precision                 & bfloat16 \\
Attention backend         & FlashAttention-3 \\
Activation recomputation  & full \\
Parallelism (TP/CP/PP/DP) & $2/4/1/4$ \\
Hardware                  & $4\times 8$ H800 nodes ($32$ GPUs) \\
Training seeds             & $1,2,42$ \\
\bottomrule
\end{tabular}
\end{table}

\begin{table}[hbp]
\centering
\small
\setlength{\tabcolsep}{10pt}
\renewcommand{\arraystretch}{1.2}
\caption{Hyper-parameters for instruction tuning Llama-3-8B-Base after
continued pretraining, using UltraChat-200K with prompt-token masking (loss on
responses only). All methods share these settings.}
\label{tab:sft-hparams}
\begin{tabular}{@{}lc@{}}
\toprule
\textbf{Hyper-parameter} & \textbf{Value} \\
\midrule
Packing window (nominal) & $131{,}072$ ($128$K) \\
Peak learning rate     & $8\times10^{-6}$ \\
Min learning rate      & $8\times10^{-7}$ \\
LR schedule            & cosine \\
Warmup ratio           & $10\%$ \\
Global batch size      & $8$ seq \\
Micro batch size       & $1$ \\
Epochs                 & $1$ \\
Optimizer              & AdamW \\
Precision              & bfloat16 \\
Activation recomputation & full \\
Training seeds        & $1,2,42$ \\
Hardware               & $4\times 8 $  H800 nodes ($32$ GPUs) \\
\bottomrule
\end{tabular}
\end{table}

\section{Evaluation Benchmark Details}
\label{app:benchmarks}

We evaluate two complementary axes. First, long-context ability on six
benchmarks covering retrieval, understanding, reasoning, and long-form
generation. Second, general short-context ability on five widely used
benchmarks, which we treat as an ablation to confirm that long-context
adaptation does not degrade general capability. Unless otherwise noted, scores
are on a $0$--$100$ scale and tasks within a benchmark are equally weighted.
Table~\ref{tab:bench-overview} summarizes the full suite, and the per-benchmark
details follow, grouped into long- and short-context benchmarks.

\begin{table}[hbp]
\centering
\small
\setlength{\tabcolsep}{4pt}
\renewcommand{\arraystretch}{1.15}
\caption{Overview of the eleven evaluation benchmarks used in this work: six
long-context benchmarks and five short-context general-ability benchmarks.
\textbf{\#Smp.}\ denotes the number of evaluation samples. ``Context'' is the
input-length regime.}
\label{tab:bench-overview}
\begin{tabular}{@{}lllll >{\raggedright\arraybackslash\hyphenpenalty=10000}p{3.1cm}@{}}
\toprule
\textbf{Benchmark} & \textbf{Type} & \textbf{\#Smp.} & \textbf{Context} & \textbf{Metric} & \textbf{Ability} \\
\midrule
\multicolumn{6}{@{}l}{\textit{Long-context benchmarks}} \\
\midrule
HELMET~\citep{helmet}            & Real+synth. & 9 tasks        & 32--128K    & Mixed$^{\dagger}$ & Retrieval, re-ranking, citation, recall, ICL \\
RULER~\citep{ruler}              & Synthetic   & $3{\times}500$ & 4--128K     & Recall            & Tracing \& aggregation \\
LongBench v2~\citep{longbenchv2} & Real        & 503            & 8K--2M w    & Accuracy          & Realistic reasoning \\
MRCR-v2~\citep{openai_mrcr}      & Synthetic   & 906            & 16--128K    & Seq-match         & Multi-needle retrieval \\
AA-LCR~\citep{aa_lcr}            & Real        & 300            & 10--100K    & LLM-judge         & Long-document reasoning \\
LongProc~\citep{ye25longproc}    & Generation  & 1600           & 0.5--8K out & Rule-based        & Procedural generation \\
\midrule
\multicolumn{6}{@{}l}{\textit{Short-context benchmarks}} \\
\midrule
IFEval~\citep{ifeval}            & Benchmark   & 541            & Short       & Rule-based        & Instruction following \\
BBH~\citep{bbh}                  & Benchmark   & 6511           & Short       & Rule-based        & Complex reasoning (CoT) \\
GSM8K~\citep{gsm8k}              & In-house    & 1319           & Short       & Verifier          & Grade-school math \\
MMLU-Pro~\citep{mmlupro}         & Benchmark   & 12032          & Short       & Rule-based        & Multi-subject knowledge \\
GPQA~\citep{gpqa}                & In-house    & 792            & Short       & Verifier          & Expert-level science \\
\bottomrule
\end{tabular}\\[2pt]
{\footnotesize $^{\dagger}$ HELMET aggregates SubEM, NDCG@10, STR-EM/Rec@5, recall,
and accuracy across its tasks. Table~\ref{tab:helmet-tasks} lists the metric used
for each task.}
\end{table}

\subsection{Long-context benchmarks}

\begin{table}[hbp]
\centering
\small
\setlength{\tabcolsep}{5pt}
\renewcommand{\arraystretch}{1.15}
\caption{Datasets and metrics of the HELMET subset used in this work, evaluated at
$32$K/$64$K/$128$K context lengths.}
\label{tab:helmet-tasks}
\resizebox{\textwidth}{!}{%
\begin{tabular}{@{}llll@{}}
\toprule
\textbf{Category} & \textbf{Dataset} & \textbf{Metric} & \textbf{Description} \\
\midrule
\multirow{2}{*}{Retrieval-augmented QA} & PopQA          & SubEM    & Open-domain QA over Wikipedia \\
                                        & JSON KV        & SubEM    & Key--value retrieval from JSON \\
\midrule
Passage re-ranking                      & MS MARCO       & NDCG@10  & Re-rank passages for a query \\
\midrule
\multirow{2}{*}{Citation}               & ALCE ASQA      & STR-EM   & Cited answer generation \\
                                        & ALCE QAMPARI   & Rec@5    & Multi-answer cited QA \\
\midrule
\multirow{3}{*}{Synthetic recall}       & RULER NIAH MK-2 & Recall  & Numeric needle, multi-key \\
                                        & RULER NIAH MK-3 & Recall  & UUID needle, multi-key \\
                                        & RULER NIAH MV   & Recall  & Multiple values per key \\
\midrule
Many-shot ICL                           & CLINC150       & Accuracy & 150-way intent classification \\
\bottomrule
\end{tabular}}
\end{table}

\paragraph{HELMET.}
Following the HELMET protocol~\citep{helmet}, we adopt nine representative tasks
spanning retrieval-augmented QA (PopQA, JSON KV), passage re-ranking (MS MARCO),
citation (ALCE ASQA/QAMPARI), synthetic recall (RULER NIAH MK-2/MK-3/MV), and
many-shot in-context learning (CLINC150), evaluated at $32$K/$64$K/$128$K
(Table~\ref{tab:helmet-tasks}). Metrics are task-specific, including substring
exact match (SubEM), NDCG@10, STR-EM/Rec@5 for citation, string-match recall, and
accuracy.

\paragraph{RULER.}
Since our HELMET subset already includes needle-in-a-haystack tasks
from RULER~\citep{ruler}, we evaluate only Variable Tracking (VT),
Common Words Extraction (CWE), and Frequent Words Extraction (FWE)
in our RULER evaluation. We report string-match
recall at context lengths ranging from $4$K to $128$K tokens, with $500$
samples per task per length.

\paragraph{LongBench v2.}
LongBench v2~\citep{longbenchv2} contains $503$ multiple-choice questions with
contexts from $8$K to $2$M words, most of which are shorter than $128$K. The
questions span single-document QA, multi-document QA, long in-context learning,
long-dialogue understanding, code-repository understanding, and long
structured-data understanding, and are annotated by difficulty (easy/hard) and
length (short/medium/long). We report the overall accuracy across all $503$
questions.

\paragraph{MRCR-v2.}
MRCR-v2~\citep{openai_mrcr} evaluates a model's ability to reproduce
the response to a specified occurrence of a repeated user request in
a long multi-turn dialogue. We evaluate $906$ samples with context
lengths ranging from $16$K to $128$K tokens across the $2$-needle,
$4$-needle, and $8$-needle settings, using the sequence-match ratio as the metric.

\paragraph{AA-LCR.}
AA-LCR~\citep{aa_lcr} evaluates extraction, reasoning, and synthesis over long
real-world documents, such as papers and financial and legal filings, of
$10$K--$100$K tokens. We use its $100$ questions and evaluate each question
$3$ times, giving $300$ runs in total. Answers are scored with an
LLM-as-a-Judge protocol using Qwen3-235B-A22B.

\paragraph{LongProc.}
LongProc~\citep{ye25longproc} evaluates the ability to integrate
dispersed information and follow procedural instructions to generate
long, structured outputs. We evaluate $1{,}600$ instances from six tasks:
HTML to TSV, Pseudocode to Code, Path Traversal, Theory-of-Mind Tracking,
Countdown, and Travel Planning. 
Each task is evaluated at different output-length tiers among $0.5$K, $2$K,
and $8$K tokens, and all tasks use task-specific rule-based metrics.

\subsection{Short-context benchmarks}

As a general-ability ablation, we verify that long-context adaptation does not
degrade short-context ability by evaluating on five widely used English
short-context benchmarks spanning instruction following, complex reasoning, mathematics,
multi-subject knowledge, and expert-level science (summarized in
Table~\ref{tab:bench-overview}).
All are single-turn and scored automatically. IFEval~\citep{ifeval}
measures adherence to programmatically verifiable format, length, and keyword
constraints. BBH~\citep{bbh} collects $27$ hard BIG-Bench tasks solved
with chain-of-thought prompting. GSM8K~\citep{gsm8k} tests multi-step
grade-school math word problems. MMLU-Pro~\citep{mmlupro} is a
reasoning-heavy, $10$-choice upgrade of MMLU. GPQA~\citep{gpqa}
poses PhD-level science questions that are hard to answer via search. GSM8K and
GPQA are scored by an answer-verification system, and the others by rule-based
metrics.

\end{document}